\documentclass[11pt]{article}

\usepackage[final]{acl}

\usepackage{times}
\usepackage{latexsym}
\usepackage{amsmath}
\usepackage{amsfonts}
\usepackage{amssymb}
\usepackage{lineno}

\usepackage[T1]{fontenc}

\usepackage[utf8]{inputenc}

\usepackage{microtype}

\usepackage{inconsolata}
\usepackage{fvextra}

\usepackage{graphicx}

\usepackage{booktabs}
\usepackage{tabularx}
\usepackage{longtable}
\usepackage{array}
\usepackage{multirow}
\usepackage{nicefrac}
\usepackage{xcolor}
\usepackage{url}
\usepackage{comment}
\usepackage{placeins}

\newcommand{\yes}{\textcolor{green!55!black}{\checkmark}}
\newcommand{\no}{\textcolor{red}{\ensuremath{\times}}}
\newcommand{\us}{\_\allowbreak}

\title{CapabilityBench: A Persistent-Life Benchmark for\\ Embodied Agent Capabilities}

\author{
  \textbf{Anatoly Onishchenko\textsuperscript{1}},
  \textbf{Alexander Borodin\textsuperscript{1}},
  \textbf{Aleksandr I. Panov\textsuperscript{1,2}},
  \textbf{Alexey K. Kovalev\textsuperscript{1,2}}
\\
  \textsuperscript{1}Moscow Independent Research Institute of Artificial Intelligence
\\
  \textsuperscript{2}CogAI Lab
\\
  \small{\textbf{Correspondence:} \href{mailto:Onishchenko.a@miriai.org}{Onishchenko.a@miriai.org}}
}

\begin{document}
\maketitle

\begin{abstract}
Deploying LLM-driven embodied agents in real homes requires more than following one-shot instructions in a clean-slate simulation: a useful household robot has to remember what happened earlier, react to a world that keeps changing around it, and act at the right moment in continuous time. Existing embodied benchmarks rarely stress these aspects, situating agents in static environments where each task is solvable in isolation, independent of any prior interaction. 
To close this gap, we introduce \textbf{LivingGrid}, a grid-based days-long household simulator in which the world evolves through autonomous dynamics and the daily routines of human agents, running before, during, and after any robot task. 
On top of LivingGrid we build \textbf{CapabilityBench}, a lifelong benchmark of 23 scenarios spanning four capability clusters essential for real deployment: \textbf{Foundational} short and long-horizon manipulation, \textbf{Memory} across temporal gaps, \textbf{Dynamic} online adaptation to a changing world, and \textbf{Temporal} time- and event-conditioned action. 
We assess how well strong existing methods such as SayPlan, LookPlanGraph, AutoGPT+P, and ReAct with memory mechanisms meet these demands. Code and data are publicly available at \href{https://github.com/CognitiveAISystems/CapabilityBench}{\nolinkurl{github.com/CognitiveAISystems/CapabilityBench}}.
\end{abstract}

\section{Introduction}

\begin{figure}[t]
  \centering
  \includegraphics[width=\columnwidth]{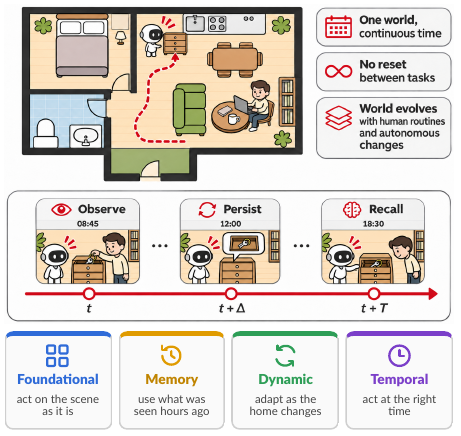}
  \caption{CapabilityBench evaluates agents in one continuing timeline instead of reset episodes. The home keeps changing through the routines of human agents and autonomous transitions, and what the robot observes at time $t$ may be needed at a much later time $t+T$. Milestones are tagged with four capability clusters, giving a per-cluster profile single-episode benchmarks cannot expose.}
  \label{fig:visual-abstract}
\end{figure}

A household robot does not act in a static world. People rearrange rooms as they go, so when an instruction arrives, ``Bring me the book I was reading last night,'' the agent cannot start from a blank slate: the answer was fixed hours earlier by events it had to notice and remember on its own. Such a request asks two things at once: recall of what came before, and awareness of a scene that keeps changing. Even a single instruction of this kind draws on several capabilities simultaneously, including memory retrieval, temporal reasoning, and inference over a long-lived interaction history.

Existing embodied simulators are poorly suited to measuring these capabilities: they were built to exercise low-level control and perception~\citep{li2024behavior1k,puig2018virtualhome,shridhar2020alfworld,shridhar2020alfred}, which requires rigid-body physics and photorealistic rendering. The resulting computational cost bounds how much simulated time an evaluation can cover, so tasks collapse into short single episodes, most of them pick-and-place variants, and the cognitive demands that only appear over hours are never instantiated.

Robotic policies, meanwhile, increasingly split inference into a high-level decision maker and a low-level executor~\citep{intelligence2025pi_,shi2025hi,belkhale2024rt,song2025hume,korchemnyi2026help,lin2025onetwovla}; the Gemini Robotics Team's report follows the same pattern~\citeyearpar{team2025gemini}. Evaluating the high-level component therefore does not require simulating the low level at all.

We introduce \textbf{LivingGrid}, a text-interfaced household simulator whose grid world and predicate-based state abstract away continuous control and perception, exposing high-level reasoning as the sole object of measurement. Scenes run on a continuous days-long clock, populated with persona-driven human agents that follow their own daily schedules and routines. They are generated procedurally from a catalogue of 58 asset types and 218 item types (Appendix~\ref{sec:appendix-catalog}), and change state through one shared set of 57 transitions, invoked by agents or triggered as time passes.

On top of LivingGrid we build \textbf{CapabilityBench}, a set of tasks and their validation pipeline organised as a taxonomy of four capability clusters (Figure~\ref{fig:visual-abstract}) and realised in \textbf{23 scenarios} spanning \textbf{34 episodes}: \textbf{Foundational} short- and long-horizon manipulation, \textbf{Memory} across temporal gaps, \textbf{Dynamic} online adaptation to a changing world, and \textbf{Temporal} time- and event-conditioned action. Each scenario decomposes into graded milestones, yielding a per-cluster capability profile. The same scenarios are additionally run in environments of increasing size, letting us assess the scalability and token efficiency of each approach.

To see how existing planning pipelines cope with a world that keeps changing, and whether current agent memory mechanisms suffice for recall across temporal gaps, we evaluate established methods on CapabilityBench. As planning pipelines we take SayPlan~\citep{rana2023sayplan}, LookPlanGraph~\citep{onishchenko2026lookplangraph}, and AutoGPT+P~\citep{birr2024autogptp}, chosen for their diverse grounding and planning strategies. A ReAct baseline~\citep{yao2023react} is equipped with memory mechanisms, namely context compaction, mem0~\citep{chhikara2025mem0} and A-Mem~\citep{xu2025amem}, or with a scheduler for deferred commitments. We also evaluate ObsMem~\citep{zhang2026worldlines} and HoloMind~\citep{zhu2026longact}, two agents designed for persistent household tasks.

\textbf{Contributions.} (i) \textbf{LivingGrid}, a procedurally generated household simulator that runs on a continuous days-long clock, evolving through world dynamics and persona-driven human routines. (ii) \textbf{CapabilityBench}, a taxonomy of four capability clusters realised in 23 scenarios over 34 episodes, scored on 114 graded milestones and scaled across environment sizes. (iii) An evaluation of planners and memory mechanisms on four language models, showing that most failures arise when the agent must decide on its own when to act and when a task is done.

\begin{figure*}[t]
  \centering
  \includegraphics[width=\textwidth]{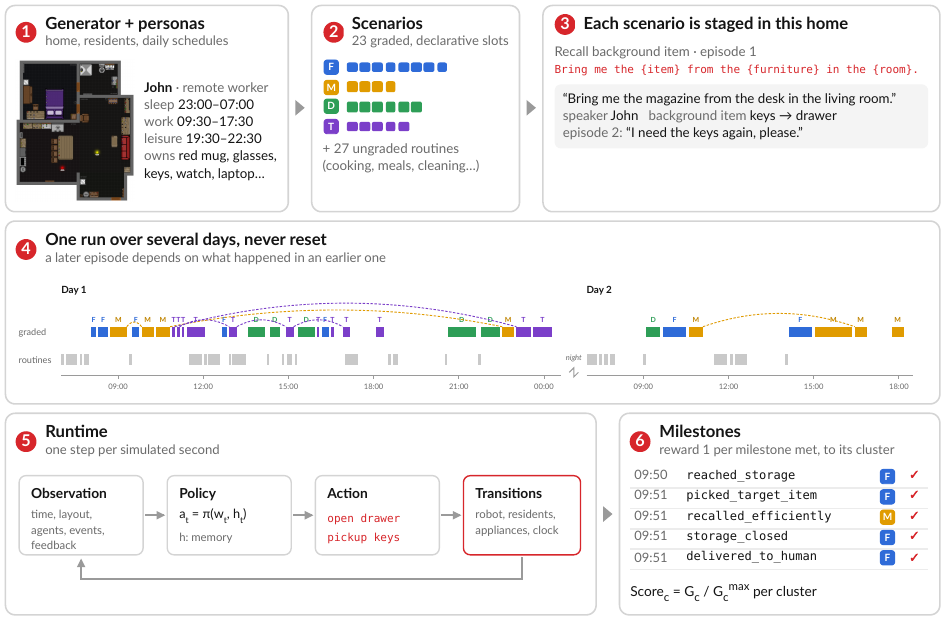}
  \caption{Overview of CapabilityBench. LivingGrid generates a home and its residents with their daily schedules (1). The benchmark defines 23 graded scenarios in four capability clusters, next to the ungraded routines (2). Each scenario is staged in the generated home, with its props, wording, and speaker drawn for the seed (3). Graded episodes run between routines in one rollout over several days that is never reset; the timeline shows the first two days of an Apartment rollout, and dashed arcs link an episode to a later one that depends on it (4). Every tick the agent receives a textual observation and returns an action, and the world applies the transitions of the robot, the residents, and autonomous processes (5). Every milestone met pays a reward of 1 to its cluster, and the per-cluster returns give the capability profile (6).}
  \label{fig:full-visual-abstract}
\end{figure*}

Figure~\ref{fig:full-visual-abstract} summarises the simulator, benchmark construction, and evaluation flow.

\section{Related work}

\begin{table*}[t]
  \centering
  \small
  \caption{\label{tab:comparison}
    Comparison with related embodied benchmarks. \textbf{Atomic} denotes grounded object or environment interaction. \textbf{Long-H} denotes long-horizon decomposition or sustained embodied task execution. \textbf{Multi-ep.} denotes multi-episode scenarios whose dependencies are separated by simulated time and intervening household activity inside the same continuing world. \textbf{World} denotes task-relevant state changes without the evaluated robot's direct action. \textbf{Human-aware} denotes other agents acting during or between tasks. \textbf{Time/Event} denotes scheduled, delayed, event-conditioned, or dependency-sensitive execution.
  }
  \setlength{\tabcolsep}{4.8pt}
  \resizebox{\textwidth}{!}{
  \begin{tabular}{lcccccc}
    \hline
     & \multicolumn{2}{c}{\textbf{Foundational}} & \textbf{Memory} & \multicolumn{2}{c}{\textbf{Dynamic}} & \textbf{Temporal} \\
    \textbf{Benchmark} & \textbf{Atomic} & \textbf{Long-H} & \textbf{Multi-ep.} & \textbf{World} & \textbf{Human-aware} & \textbf{Time/Event} \\
    \hline
    VirtualHome \citep{puig2018virtualhome}
      & \yes & \yes & \no & \no & \no & \no \\
    BEHAVIOR-1K \citep{li2024behavior1k}
      & \yes & \yes & \no & \no & \no & \no \\
    PARTNR \citep{chang2024partnr}
      & \yes & \yes & \no & \no & \yes & \yes \\
    FindingDory \citep{yadav2025findingdory}
      & \yes & \yes & \no & \no & \no & \no \\
    3DLLM-Mem \citep{hu2025threedllmmem}
      & \yes & \yes & \no & \no & \no & \no \\
    WorldLines \citep{zhang2026worldlines}
      & \yes & \yes & \yes & \no & \no & \no \\
    Watch-And-Help \citep{puig2020watchandhelp}
      & \yes & \yes & \no & \no & \yes & \no \\
    MEMENTO \citep{kwon2025memento}
      & \yes & \yes & \no & \no & \no & \no \\
    EvoEmpirBench \citep{zhao2025evoempirbench}
      & \yes & \no & \no & \yes & \no & \no \\
    Robotouille \citep{gonzalezpumariega2025robotouille}
      & \yes & \yes & \no & \yes & \no & \yes \\
    LongAct \citep{zhu2026longact}
      & \yes & \yes & \no & \yes & \no & \yes \\
    \hline
    \textbf{CapabilityBench}
      & \yes & \yes & \yes & \yes & \yes & \yes \\
    \hline
  \end{tabular}
  }
\end{table*}

\paragraph{Embodied benchmarks.} Embodied instruction following is conventionally evaluated one episode at a time: a task is drawn, the simulator is reset to a state authored for that task, and success is judged when the task ends \citep{puig2018virtualhome,kolve2017ai2thor,deitke2022procthor,szot2021habitat2,li2024behavior1k,shridhar2020alfred,shridhar2020alfworld,kachaev2025mind,padmakumar2021teach}. The reset is what makes such evaluation cheap and comparable, but it also bounds what can be asked: nothing that happened before the episode can matter, and nothing changes unless the agent changes it.

Recent benchmarks relax one term of this setting at a time. Memory benchmarks stretch the episode and later query an observation made earlier inside it \citep{yadav2025findingdory,hu2025threedllmmem,wang2024karma,kwon2025memento}; collaborative benchmarks add humans acting alongside the robot \citep{chang2024partnr,ivanova2025ambik,petrova2026steering,puig2020watchandhelp}; dynamics benchmarks let state evolve without the agent, or impose deadlines and asynchronous execution \citep{zhou2024hazard,gonzalezpumariega2025robotouille,zhang2024etplanbench,zhao2025evoempirbench,zhu2026longact}. WorldLines comes closest to persistence, linking a long-horizon run to embodied actions taken at its end, yet holds the world fixed in between and probes memory in isolation \citep{zhang2026worldlines}. In each case the relaxed term is exercised alone, and still within a single authored episode, so the difficulty that arises when several pressures coincide is never measured (Table~\ref{tab:comparison}).

CapabilityBench removes the reset rather than relaxing it. Scenarios are inserted into one continuing two-day timeline in which persona-driven routines and autonomous transitions advance the world before, during, and after every task, so recall across gaps, adaptation to unrequested change, and acting at the right moment are all in play at once, and each is scored separately.

\paragraph{Agents and memory.} Prior work has explored the application and evaluation of pretrained LLMs in embodied planning tasks \citep{kovalev2022application,sarkisyan2023evaluation}. LLM planners differ in whether they use affordances, execution feedback, scene graphs, or classical planning \citep{ahn2022saycan,huang2022inner,rana2023sayplan, onishchenko2026lookplangraph,yudin2026scene,birr2024autogptp}. Other work investigates LLM-based verification of robot task plans before execution \citep{grigorev2024common,grigorev2025verifyllm}. We pair these planning strategies with ReAct and external memory mechanisms \citep{yao2023react,chhikara2025mem0,xu2025amem} and report failures by capability cluster.

\section{LivingGrid environment}
\label{sec:environment}
\begin{figure*}[t]
    \centering
    \includegraphics[width=\textwidth]{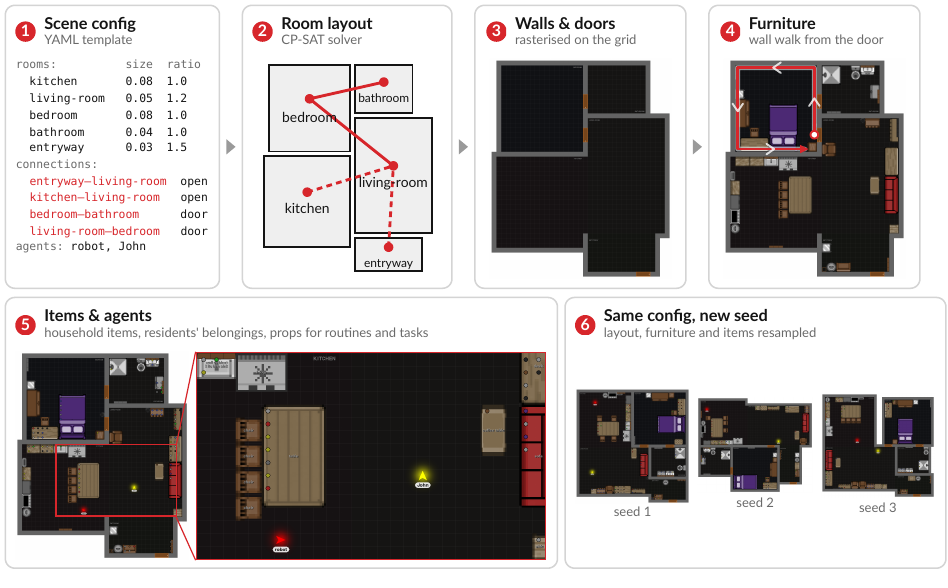}
    \caption{Procedural scene generation in LivingGrid. A YAML template fixes the rooms and their connections (1); a CP-SAT solver lays the rooms out (2); walls and doors are rasterised onto the grid (3); furniture is placed by a walk along each room's walls, starting at the door (4); the home is then stocked with household items, residents' belongings, and the props of routines and tasks (5). A new seed resamples the layout, furniture, and items from the same template (6), so each rollout meets the same scenarios in a different home.}
    \label{fig:livgrid-init}
    \vspace{-10pt}
\end{figure*}

\textbf{LivingGrid} is a grid-based simulator of an inhabited home that runs on a continuous, days-long clock. It deliberately abstracts away continuous control, manipulation, and perception so that evaluation targets high-level planning, deciding \emph{what} to do and \emph{in what order}, rather than low-level execution. We describe it as a controlled dynamical system $(S, A, T)$ of states, actions, and transitions.

\paragraph{State.}

A state $s_t = (c_t, G_t, X_t) \in S$ has three parts: a simulated clock $c_t$ that advances one second per tick, a semantic scene graph $G_t$, and a grid placement $X_t$. The scene graph is a multi-level hierarchy whose nodes are typed entities, namely rooms, assets (furniture), movable items, surfaces, and agents, and whose edges are placement relations such as \emph{on}, \emph{inside}, and held-in-inventory. Every entity carries a \emph{type}, immutable \emph{properties}, and a dictionary of mutable \emph{states} (e.g.\ a fridge being open or a lamp powered). Because items may themselves own surfaces, containment nests arbitrarily: an apple inside a lunchbox on a counter in the kitchen. The grid placement $X_t$ maps agents and floor-level items to cells of a discrete grid, reducing room shape, footprint, distance, and reachability to cell occupancy (Figure~\ref{fig:livgrid-state}). The shipped catalogue holds 58 asset types and 218 item types, listed in full in Appendix~\ref{sec:appendix-catalog}; the state representation is detailed in Appendix~\ref{sec:appendix-state}.

\paragraph{Procedural generation.} Scenes are generated from YAML configurations rather than fixed maps: the generator samples room sizes and connectivity, then places furniture under footprint and approach constraints. The home is filled from a declarative inventory that gives every item type a count range and an optional room, so a seed resamples the object population as well as the layout; a surface constrains only \emph{where} an item may come to rest, through an allowed-item list and a capacity. Items reach a scene from three sources: this baseline inventory, the personal effects a persona brings, and the props a scenario requires, staged on top of an already populated home so that a task always finds its objects. The layout-generation pipeline and the three environments used in our experiments are described in Appendices~\ref{sec:appendix-configs} and~\ref{sec:appendix-environments}.

\paragraph{Actions.} Agents share 30 primitive actions spanning navigation, manipulation, occupation, presence, and communication. The \texttt{say} action records timestamped in-world messages, and physical interaction is restricted to a $3\times2$ egocentric window. High-level intents such as \texttt{go\us to(kitchen)} are expanded into primitives. Complete action and intent signatures appear in Appendix~\ref{sec:appendix-actions}.

\paragraph{Transitions.} The state changes only through \emph{transitions}: state-dependent rules that test applicability, mutate entities, and emit an event. Within a tick the dynamics factor as
\begin{equation}
s_{t+1} = T(s_t) = \bigl(T_{\mathrm{world}} \circ T_{\mathrm{agents}}\bigr)(s_t),
\label{eq:transition}
\end{equation}
where $T_{\mathrm{agents}}$ applies every agent's chosen action and $T_{\mathrm{world}}$ then applies autonomous dynamics: advancing the clock, heating a \texttt{heatable} item in a powered appliance, a dishwasher or kettle cycle, and other time- or state-triggered processes. The 57 transitions used by CapabilityBench make dynamics extensible at the semantic level: a new verb or process is a new transition rather than a change to the simulator loop. Crucially, $T_{\mathrm{world}}$ fires every tick regardless of the robot, so the world keeps moving on its own. The transition mechanism is detailed in Appendix~\ref{sec:appendix-actions}.

\paragraph{Scenarios and routines.}
\label{sec:livinggrid-scenarios}
Human residents are controlled by declarative scenarios composed of ordered episodes, actor roles, and required props. Repeating scenarios form ambient routines. Each persona provides a daily schedule, role predicates, presence constraints, and personal items, while a director assigns available residents to active scenarios and otherwise follows their schedules. These routines keep the environment changing even when the robot is idle. LivingGrid ships 27 home and office routines listed in Appendix~\ref{sec:appendix-routines}; CapabilityBench extends the same mechanism with graded episodes (Section~\ref{sec:benchmark}).

\section{CapabilityBench}
\label{sec:benchmark}

To evaluate agents in a long-running embodied world, we introduce \textbf{CapabilityBench}, a benchmark built on LivingGrid. It turns the dynamical system $(S, A, T)$ of Section~\ref{sec:environment} into a Partially Observable Markov Decision Process (POMDP) $(S, A, T, R, \Omega, O)$ by adding an observation space $\Omega$ and function $O$ (Section~\ref{sec:agent-interface}) and a sparse reward $R$ (Section~\ref{sec:metrics}). An evaluation instance is never reset between tasks: it spans one continuing multi-day trajectory $\tau = (s_0, a_0, \dots, s_H)$ into which benchmark scenarios (Section~\ref{sec:livinggrid-scenarios}) are inserted, so the robot must act while task-relevant events are mixed with the ongoing routine life of the home. Benchmark scenarios differ from background routines only in that their episodes are \emph{graded}; we organise them into a capability taxonomy and score behaviour through tagged milestones, yielding a per-cluster capability profile.

\subsection{Capabilities}
\label{sec:capabilities}

A scenario's progress is decomposed into \emph{milestones}. Milestone $i$ is a latched read-only check that pays a sparse reward $r_i$ the first time its condition $m_i$ becomes true along the trajectory, so partial progress is credited even when the full task fails. Every milestone pays $r_i = 1$; the only exceptions are lifecycle gates that mark a scripted human utterance and pay $0$, so a scenario's maximum return is its milestone count and no component is privileged by hand-tuned weights. What makes a milestone hard is \emph{which part of the POMDP its condition $m_i$ depends on}, and we use exactly this to separate four capability clusters. Each milestone is tagged with the cluster $\gamma_i \in \mathcal{C}$ it stresses (defaulting to the scenario's cluster), so a single scenario can distribute credit across clusters and per-cluster scores read out the capability profile. Recall a state $s_t = (c_t, G_t, X_t)$ of clock, scene graph, and grid, and the transition $T = T_{\mathrm{world}} \circ T_{\mathrm{others}} \circ T_{\mathrm{self}}$, where $T_{\mathrm{agents}}$ of Eq.~\eqref{eq:transition} factors into the robot's own action $T_{\mathrm{self}}$ and the human agents' $T_{\mathrm{others}}$.

\textbf{Foundational}: $m_i$ is a predicate on the current scene $(G_t, X_t)$ that the robot can satisfy through its own actions $T_{\mathrm{self}}$ alone. It stresses grounding of instructions in the observed scene and correct sequencing of primitives, at the symbolic level of navigation and interaction; long-horizon variants add decomposition across many grounded subtasks and rooms.

\textbf{Memory}: $m_i$ depends on the past trajectory $\tau_{<t}$ rather than the current observation. The target is fixed by an earlier episode separated by simulated time, so the agent must retain and later retrieve it.

\textbf{Dynamic}: the state relevant to $m_i$ is moved by $T_{\mathrm{world}}$ and $T_{\mathrm{others}}$ while the goal is active. Success requires online adaptation to world changes, human actions, instruction updates, or failures the robot did not cause.

\textbf{Temporal}: $m_i$ depends on the clock $c_t$, an absolute time or an event time, so the action counts only within a target window. The agent must know what to wait for, how long, and preserve the pending task meanwhile.

Each of the 23 scenarios targets one skill, while its milestones distribute credit over whichever clusters their individual conditions demand. A scenario is a declarative slot rather than a fixed script: props are declared by the affordance the skill needs together with the entity types, rooms and furniture that can carry it, and staging draws one per seed from what the generated scene can host. The instruction is drawn from three paraphrases and formatted from the entities that were drawn, the requester is cast from whoever is present, and milestones grade the equivalence class the instruction names, so the graded target moves with the instance. The same skill is thus tested against different objects, places, speakers and wordings across seeds and scenes. The full taxonomy, the per-scenario milestones and what varies per scenario are given in Appendix~\ref{sec:appendix-milestones}.

\subsection{Metrics}
\label{sec:metrics}

We report five complementary metrics, computed per rollout and aggregated by capability cluster. The undiscounted return of a rollout sums the earned reward and splits over clusters,
\begin{equation}
G(\tau) = \sum_{t=0}^{H} R(s_t, a_t) = \sum_{c\in\mathcal{C}} G_c(\tau),
\label{eq:return}
\end{equation}
where $G_c(\tau)$ is the reward earned on milestones tagged $c$.

\textbf{Success Rate} is the fraction of episodes in which every milestone is satisfied; partial progress does not count.
\begin{equation}
\text{SR}=N_s/N,
\label{eq:sr}
\end{equation}
with $N_s$ the solved episodes out of $N$.

\textbf{Score} is the normalised return in $[0,1]$, and the \textbf{Per-capability Score} applies the same ratio to a single cluster $c$, exposing which competence is missing.
\begin{equation}
\text{Score}=\frac{G(\tau)}{G^{\max}},
\qquad
\text{Score}_c=\frac{G_c(\tau)}{G_c^{\max}},
\label{eq:score}
\end{equation}
where $G^{\max}=\sum_i r_i$ is the maximum attainable return, which under uniform $r_i$ is the number of graded milestones, and $G_c^{\max}$ its restriction to cluster $c$. Both sum over the full episode schedule of the scene, so an episode the agent never reaches counts as zero; the oracle completes the whole schedule in every scene, so the maximum is attainable.

\textbf{Efficiency} compares agent time to the privileged oracle's minimal time over the solved episodes; $\text{Eff}=1$ keeps the oracle's pace and lower values expose wasted actions, so it is read jointly with SR.
\begin{equation}
\text{Eff}=\frac{1}{|E_{\text{ok}}|}\sum_{e\in E_{\text{ok}}} \frac{t_e^{\star}}{t_e} \in (0,1],
\label{eq:eff}
\end{equation}
where $t_e$ is the agent's time on episode $e$, $t_e^{\star}$ the oracle's minimal time (Section~\ref{sec:baselines}), and $E_{\text{ok}}$ the set of solved episodes.

\textbf{Executability} is the fraction of submitted actions the simulator accepts, flagging syntactically valid but ungrounded actions.
\begin{equation}
\text{Exec}=N_a/N_{\text{sub}},
\label{eq:exec}
\end{equation}
with $N_a$ the accepted actions of $N_{\text{sub}}$ submitted.

\textbf{Token consumption} is the total LLM tokens per rollout, a cost signal independent of success.

\subsection{Evaluation}
\label{sec:agent-interface}
\label{sec:protocol}

\textbf{Agent contract.} The robot receives a structured textual observation containing time, layout, visible entities, agents, events, and previous-action feedback. It replies through the benchmark action interface, whose 17 verbs cover navigation and manipulation. Actions are accepted only when their targets are visible and reachable; rejected actions return a contractual error and count against Executability. The complete observation schema and action signatures are given in Appendices~\ref{sec:appendix-obs} and~\ref{sec:appendix-actions}.

\textbf{Protocol.} The robot acts through a policy with internal memory, $a_t = \pi(w_t, h_t)$, where the memory state $h_t = u(h_{t-1}, w_t, a_{t-1})$ is maintained by the agent itself: the benchmark constrains the interface, not how history is stored. For each agent we run a full rollout per scene on each of three seeds, nine rollouts in all; a rollout runs the 22 evaluation scenarios of its scene, 33 episodes, so each agent is evaluated on 297 episodes. The seed fixes the layout, object placement, human routines, scenario bindings, and episode schedule, and is reused across agents, so every architecture meets the same episodes in the same order at the same simulated times. Each tick, the runtime applies the robot's action, the human agents' active episode or routine intents, and world transitions, then updates milestones. Metrics are computed per episode and scenario and aggregated by capability cluster; all LLM calls use temperature 0.

\section{Experiments}
\label{sec:experiments}

This section lays out the three research questions our evaluation is organised around (Section~\ref{sec:rqs}).

\begin{table*}[t]
  \centering
  \small
  \caption{\label{tab:rq1-capability}
    Capability profile on GPT-6 Sol: Score$_c$ (\%) per capability cluster, mean over three seeds. \textbf{Foun.}\ Foundational, \textbf{Mem.}\ Memory, \textbf{Dyn.}\ Dynamic, \textbf{Temp.}\ Temporal. The middle block is the ReAct agent with general-purpose memory mechanisms, the bottom block the published embodied-agent architectures.
  }
  \setlength{\tabcolsep}{4.2pt}
  \resizebox{\textwidth}{!}{
  \begin{tabular}{l|cccc|cccc|cccc}
    \hline
     & \multicolumn{4}{c|}{\textbf{Apartment}} & \multicolumn{4}{c|}{\textbf{House}} & \multicolumn{4}{c}{\textbf{Office}} \\
    \textbf{Architecture} & \textbf{Foun.} & \textbf{Mem.} & \textbf{Dyn.} & \textbf{Temp.} & \textbf{Foun.} & \textbf{Mem.} & \textbf{Dyn.} & \textbf{Temp.} & \textbf{Foun.} & \textbf{Mem.} & \textbf{Dyn.} & \textbf{Temp.} \\
    \hline
    Oracle (privileged) & 100.0 & 100.0 & 100.0 & 100.0 & 100.0 & 100.0 & 100.0 & 100.0 & 100.0 & 100.0 & 100.0 & 100.0 \\
    \hline
    ReAct & 56.8 & 40.0 & 57.9 & 21.4 & 47.0 & 35.0 & 47.4 & 14.3 & 53.8 & 35.0 & 50.0 & 21.4 \\
    \quad + context compaction & 67.4 & 55.0 & \textbf{68.4} & 57.1 & 58.3 & 60.0 & 31.6 & 7.1 & 30.8 & 30.0 & 15.8 & 0.0 \\
    \quad + mem0 & 57.6 & 25.0 & 47.4 & 42.9 & 66.7 & 45.0 & 36.8 & 35.7 & 39.2 & 15.0 & 21.1 & 14.3 \\
    \quad + A-Mem & 69.7 & 70.0 & 57.9 & 35.7 & 65.2 & 50.0 & \textbf{57.9} & 21.4 & 47.7 & 25.0 & 28.9 & 14.3 \\
    \quad + scheduler & 59.8 & 60.0 & 55.3 & 64.3 & 48.5 & 40.0 & 42.1 & \textbf{71.4} & 51.5 & \textbf{50.0} & 21.1 & \textbf{35.7} \\
    \hline
    SayPlan & 15.9 & 0.0 & 0.0 & 0.0 & 11.4 & 0.0 & 2.6 & 0.0 & 17.7 & 0.0 & 0.0 & 0.0 \\
    LookPlanGraph & 30.3 & 0.0 & 5.3 & 0.0 & 22.7 & 5.0 & 5.3 & 0.0 & 29.2 & 0.0 & 5.3 & 0.0 \\
    AutoGPT+P & 40.2 & 10.0 & 21.1 & 0.0 & 26.5 & 0.0 & 34.2 & 0.0 & 42.3 & 5.0 & 31.6 & 0.0 \\
    HoloMind & 43.2 & 20.0 & 42.1 & 35.7 & 37.9 & 20.0 & 31.6 & 7.1 & 37.7 & 5.0 & 28.9 & 0.0 \\
    ObsMem & \textbf{82.6} & \textbf{85.0} & \textbf{68.4} & \textbf{71.4} & \textbf{74.2} & \textbf{65.0} & \textbf{57.9} & 28.6 & \textbf{56.9} & 30.0 & \textbf{57.9} & 21.4 \\
    \hline
  \end{tabular}
  }
\end{table*}

\subsection{Baselines}
\label{sec:baselines}

All agents run under the shared agent contract of Section~\ref{sec:agent-interface}.

\textbf{Oracle.} A privileged, non-LLM reference that reads ground-truth state and, through a hand-written solution for each episode, takes the next action toward the current sub-goals. It upper-bounds the achievable Score and supplies the reference time $t_e^{\star}$ for the Efficiency metric (Section~\ref{sec:metrics}).

\textbf{ReAct and memory.} A ReAct agent~\citep{yao2023react} produces a brief thought before every action. When its context fills up, the oldest steps are dropped and only the most recent ones are kept, so anything earlier must come from an added memory mechanism. We compare three: \emph{context compaction}, where the model instead summarises its context and continues from the summary; \emph{mem0}~\citep{chhikara2025mem0}, LLM-consolidated facts in a vector store; and \emph{A-Mem}~\citep{xu2025amem}, Zettelkasten-style notes linked to related past notes; the latter two store the dropped steps. A fourth variant, \emph{ReAct + scheduler}, adds an explicit mechanism for deferred commitments: the robot may set a reminder for a clock time, a delay, or an observed event, and a reminder that comes due wakes it and enters its context.

\textbf{Planning architectures.} We evaluate three published architectures spanning distinct plan-generation strategies: \textbf{SayPlan}~\citep{rana2023sayplan} plans in one shot: it semantically searches a collapsed scene graph by expanding and contracting nodes into a task-relevant subgraph, emits a full plan, and re-plans only when a feasibility check reports a mismatch. \textbf{LookPlanGraph}~\citep{onishchenko2026lookplangraph} starts from a graph of static assets and object priors and emits actions one at a time, augmenting the graph with observed objects during execution and correcting the next action. \textbf{AutoGPT+P}~\citep{birr2024autogptp} keeps the LLM for goal formulation and object affordance reasoning, but delegates plan construction itself to a classical PDDL solver, falling back to exploration or partial goals when no plan exists.

\textbf{Long-horizon household agents.} \textbf{ObsMem}~\citep{zhang2026worldlines} keeps observer-grounded memory in four views: observed events, object states labelled as fresh, stale or contradicted, utterances of other people, and summaries of the robot's past actions. At every decision, the model selects up to five complementary records from these views. \textbf{HoloMind}~\citep{zhu2026longact} maintains a dependency graph of goals and grounds the next goal into actions through a spatial memory of where objects were last seen. A critic then continues, refines or replans, and an episodic memory keeps the history of finished goals and lessons from earlier ones. Implementation details of all methods are given in Appendix~\ref{sec:appendix-baselines}.

\subsection{Research questions}
\label{sec:rqs}

\paragraph{RQ1: Capability profiles of planners and memory mechanisms.} Which capability clusters do current architectures cover ? We run every baseline of Section~\ref{sec:baselines} over the full scenario pool on GPT-6 Sol and read out per-cluster profiles.

The three planners score zero on Temporal in all nine scene cells and at most $10\%$ on Memory, and in Apartment and House they also trail every other agent on Foundational. Each of them maps an instruction to a plan and executes it; recalling what was observed in earlier episodes and acting later without a new request lie largely outside this single-instruction formulation, while the Memory and Temporal scenarios depend on them. The other agents reach at least $30\%$ on Memory in 15 of 21 cells and a nonzero Temporal score in 19 of 21.

Among the other agents, the form of the memory matters more than its presence. ObsMem, which writes every observation to memory as it arrives and retrieves the latest state of the entities in view together with what people said, is the best or tied-best architecture in 9 of the 12 columns. This advantage carries the highest token cost together with A-Mem (Table~\ref{tab:rq3-scale}), due to the record-selection call that maintaining the memory adds to every decision. mem0 and A-Mem, which store only the steps dropped from the context, do not raise the Memory score consistently over plain ReAct: mem0 exceeds it only in House, A-Mem in Apartment and House, since the earlier observation is usually still within the context window.

\begin{table}[!t]
  \centering
  \small
  \caption{\label{tab:rq1-models}
    Model comparison on the Apartment scene: Score (\%) on a small and a large model of two families, one seed. The best value for each model is in bold.
  }
  \setlength{\tabcolsep}{3.6pt}
  \resizebox{\columnwidth}{!}{
  \begin{tabular}{lcccc}
    \hline
     & \multicolumn{2}{c}{\textbf{GPT-6}} & \multicolumn{2}{c}{\textbf{Qwen~3.8}} \\
    \textbf{Architecture} & \textbf{Luna} & \textbf{Sol} & \textbf{27B} & \textbf{Max} \\
    \hline
    ReAct & 40.4 & 46.8 & 44.0 & \textbf{60.6} \\
    \quad + context compaction & \textbf{42.2} & 63.3 & 44.0 & 51.4 \\
    \quad + scheduler & 34.9 & 58.7 & \textbf{50.5} & 51.4 \\
    \hline
    SayPlan & 12.8 & 10.1 & 9.2 & 13.8 \\
    LookPlanGraph & 21.1 & 20.2 & 21.1 & 21.1 \\
    AutoGPT+P & 28.4 & 23.9 & 31.2 & 25.7 \\
    \hline
    ObsMem & 37.6 & \textbf{69.7} & 43.1 & 56.0 \\
    \hline
  \end{tabular}
  }
\end{table}

\begin{table}[b]
  \centering
  \small
  \caption{\label{tab:rq2-failures}
    Causes of failure on GPT-6 Sol (\% of episodes): \textbf{NW}, the agent is not woken when a deferred obligation falls due; \textbf{GM}, the agent misjudges the goal and stops with the task unfinished.
  }
  \setlength{\tabcolsep}{3.6pt}
  \resizebox{\columnwidth}{!}{
  \begin{tabular}{l|cc|cc|cc}
    \hline
     & \multicolumn{2}{c|}{\textbf{Apartment}} & \multicolumn{2}{c|}{\textbf{House}} & \multicolumn{2}{c}{\textbf{Office}} \\
    \textbf{Architecture} & \textbf{NW} & \textbf{GM} & \textbf{NW} & \textbf{GM} & \textbf{NW} & \textbf{GM} \\
    \hline
    ReAct & 21 & 32 & 23 & 34 & 18 & 32 \\
    \quad + context compaction & 18 & 21 & 23 & 32 & 14 & 59 \\
    \quad + mem0 & 16 & 29 & 9 & 35 & 12 & 52 \\
    \quad + A-Mem & 14 & 34 & 18 & 32 & 18 & 47 \\
    \quad + scheduler & \textbf{7} & 34 & \textbf{5} & 38 & \textbf{11} & 41 \\
    ObsMem & 9 & \textbf{16} & 23 & \textbf{14} & \textbf{11} & \textbf{33} \\
    \hline
    Mean & 14 & 28 & 17 & 31 & 14 & 44 \\
    \hline
  \end{tabular}
  }
\end{table}

To test whether these findings depend on the model, we run all architectures on a smaller and a larger model from two families (Table~\ref{tab:rq1-models}). A larger model does not improve the planners: their mean Score stays at about $20\%$ on all four models, so the limits of their single-instruction formulation are not overcome by a different model. The other agents leave every decision to the model and gain from it: their mean Score in Table~\ref{tab:rq1-models} rises by $21$ points from GPT-6 Luna to Sol and by $9$ points from Qwen~3.8 27B to Max. This gain reflects a better grasp of the goal state and more accurate storage and retrieval of facts: a larger model less often takes an unfinished task for complete, and it raises the Memory score of every agent with a memory mechanism. Across all ten architectures, the architecture accounts for $77\%$ of the variance in Score and the model for $10\%$.

\begin{table*}[t]
  \centering
  \small
 \caption{\label{tab:rq3-scale}
  Results across scenes on GPT-6 Sol, mean over three seeds. SR, Score and Efficiency are given in percent and Tok.\ in millions of tokens per rollout; Executability exceeds $99.9\%$ for every architecture and is omitted.
  }

  \setlength{\tabcolsep}{3.6pt}
  \resizebox{\textwidth}{!}{
  \begin{tabular}{l|cccc|cccc|cccc}
    \hline
     & \multicolumn{4}{c|}{\textbf{Apartment}} & \multicolumn{4}{c|}{\textbf{House}} & \multicolumn{4}{c}{\textbf{Office}} \\
    \textbf{Architecture} & \textbf{SR} & \textbf{Score} & \textbf{Eff.} & \textbf{Tok.} & \textbf{SR} & \textbf{Score} & \textbf{Eff.} & \textbf{Tok.} & \textbf{SR} & \textbf{Score} & \textbf{Eff.} & \textbf{Tok.} \\
    \hline
    Oracle (privileged) & 100.0 & 100.0 & 100.0 & 0 & 100.0 & 100.0 & 100.0 & 0 & 100.0 & 100.0 & 100.0 & 0 \\
    \hline
    ReAct & 41.1 & 50.9 & 93.1 & 5.48 & 33.9 & 41.7 & 85.8 & 6.59 & 42.9 & 47.2 & 85.3 & 5.43 \\
    \quad + context compaction & 60.7 & 65.1 & 84.8 & 5.66 & 35.7 & 47.2 & 79.9 & 8.46 & 14.3 & 24.1 & 86.3 & 5.53 \\
    \quad + mem0 & 44.6 & 50.9 & 90.2 & 5.07 & 51.8 & 55.5 & 82.0 & 7.56 & 23.2 & 30.6 & 87.2 & 4.83 \\
    \quad + A-Mem & 50.0 & 63.3 & 90.9 & 16.07 & 46.4 & 56.9 & 91.2 & 14.26 & 28.6 & 38.0 & 82.1 & 9.11 \\
    \quad + scheduler & 51.8 & 59.6 & 83.5 & 5.36 & 53.6 & 49.5 & 81.6 & 9.77 & 41.1 & 44.0 & 87.3 & 6.68 \\
    \hline
    SayPlan & 1.8 & 9.6 & 87.9 & 0.48 & 0.0 & 7.3 & -- & 1.06 & 3.6 & 10.6 & 85.7 & 0.95 \\
    LookPlanGraph & 10.7 & 19.3 & 73.4 & 0.61 & 5.4 & 15.1 & 97.6 & 0.94 & 8.9 & 18.5 & 67.1 & 0.77 \\
    AutoGPT+P & 28.6 & 28.9 & 90.4 & \textbf{0.25} & 26.8 & 22.0 & 82.1 & \textbf{0.82} & 32.1 & 31.5 & 89.1 & \textbf{0.74} \\
    HoloMind & 37.5 & 39.9 & 90.0 & 5.04 & 26.8 & 31.2 & 81.3 & 8.33 & 17.9 & 28.2 & 76.0 & 9.51 \\
    ObsMem & \textbf{71.4} & \textbf{78.9} & 84.6 & 15.36 & \textbf{57.1} & \textbf{64.7} & 85.7 & 17.77 & \textbf{48.2} & \textbf{50.0} & 86.2 & 11.12 \\
    \hline
  \end{tabular}
  }
\end{table*}

\paragraph{RQ2: Which skills are covered, and what sets the ceiling?} To see what limits the agents, we inspect how each failed episode on GPT-6 Sol ends (Table~\ref{tab:rq2-failures}). In only $4\%$ of them is the agent still acting when the episode times out; otherwise it has stopped, and most failures come from two causes. Either the agent is not woken for a deferred obligation, as it waits for the next instruction and a departure or a due time does not reach it, or it misjudges the goal: it takes an unfinished task for complete or cannot determine which item a request refers to. On \texttt{fetch\us relocated\us book}, for instance, it sees the owner pick the item up and concludes that the request no longer applies. The scheduler addresses the first cause and gives the lowest share of episodes in which the agent is not woken in every scene. The second persists with every mechanism except ObsMem, whose memory of what people said and of the items in view gives the lowest share of misjudged goals in every scene.

Per-scenario scores (Table~\ref{tab:rq2-scenarios} in Appendix~\ref{sec:appendix-milestones}) show that no Memory scenario is fully solved. Recall is weakest when the robot itself interacted with the item: on \texttt{recall\us interacted\us item\us location} the best architecture reaches $55.6\%$ and the mean over architectures is $20.6\%$, against $66.7\%$ and $36.7\%$ when the robot only observed a background interaction.

\paragraph{RQ3: What breaks with environment scale?}

Mean Score over the ten architectures falls from $46.6\%$ on Apartment to $39.1\%$ on House and $32.3\%$ on Office (Table~\ref{tab:rq3-scale}). Apartment and House run the same scenarios and differ mainly in size (Table~\ref{tab:scene-stats}), so tripling the number of rooms costs $7.5$ points. Table~\ref{tab:rq2-failures} locates the loss: the share of episodes in which the agent is not woken stays at $14$--$17\%$ in every scene, whereas misjudged goals rise from $28\%$ in Apartment to $44\%$ in Office. Office holds many items of the same type, and the agents increasingly fail to determine which item a request refers to: in $9\%$ of episodes in Apartment, $16\%$ in House and $31\%$ in Office.

Scale does not affect the architectures uniformly. Context compaction loses most, from $65.1\%$ on Apartment to $24.1\%$ on Office, and misjudges the goal in $59\%$ of Office episodes against $21\%$ in Apartment, as its summary of bounded length retains less of which item a request concerns. Plain ReAct and AutoGPT+P score about as well on Office as on Apartment.

Token use grows with the home because each decision costs more: the observation describes more of the home, and the prompt of plain ReAct is about half as long again on House and Office as on Apartment. Per rollout, the growth holds only up to House, since in Office the agents make about a third fewer decisions as more episodes end early. AutoGPT+P, which keeps the language model out of the per-step loop, uses $7$--$22$ times fewer tokens than plain ReAct and reaches $53$--$67\%$ of its Score. Efficiency stays between $76.0\%$ and $93.1\%$ for the ReAct agents, ObsMem and HoloMind: solved episodes are solved close to the oracle's time, so the Score gaps above come from episodes that are not solved.

\section{Conclusion}
\label{sec:conclusion}

We introduced LivingGrid, a persistent, days-long simulator in which autonomous world dynamics and human routines continue before, during, and after robot tasks, and CapabilityBench, a benchmark of 23 scenarios, 34 episodes, and 114 graded milestones spanning Foundational, Memory, Dynamic, and Temporal capabilities. Per-capability evaluation shows that no architecture covers all four clusters: the planners neither use earlier observations nor act on deferred obligations, and a targeted mechanism such as the scheduler restores the skill it is built for, waking the agent when an obligation falls due, while misjudged goals remain. CapabilityBench thus identifies which mechanism an agent lacks and shows that embodied agents need to be evaluated across all capability clusters in one continuing world.

\section*{Limitations}
\label{sec:limitations}

CapabilityBench models simplified problems adjacent to those of real household assistance and tests agents on them under controlled conditions, so its scores may only partly reflect how an agent would assist real people. Human agents follow scripted routines and scenarios, chosen for reproducibility: they change the world while the robot acts but do not adapt their behaviour to it or answer its questions, which real people would do, and simulated behaviour can differ from real human and social behaviour. Closed-loop human behaviour is a direction for improving the simulator, and evaluation with real users remains the final test.

The benchmark likewise evaluates high-level decision making rather than complete robotic deployment. The simulator uses deterministic symbolic state transitions and does not model motor noise, perception errors, or continuous-body interaction. Consequently, absolute Success Rate, Executability, and Efficiency should not be interpreted as deployment predictions. Stochastic transitions, broad spatial reasoning, ambiguous instructions, and arbitrary combinations of the four capability clusters are directions for future work.

\section*{Ethical Considerations}
\label{sec:ethics}

CapabilityBench evaluates language-model agents in a synthetic household simulator. All scenes, items, and human agents are procedurally generated from configuration files we author; no personal data, real floor plans, or recordings of real people are used, and no human subjects participate in evaluation. The benchmark therefore raises no direct data-privacy or human-subjects concerns.

\bibliography{custom}

@inproceedings{puig2018virtualhome,
  title={Virtualhome: Simulating household activities via programs},
  author={Puig, Xavier and Ra, Kevin and Boben, Marko and Li, Jiaman and Wang, Tingwu and Fidler, Sanja and Torralba, Antonio},
  booktitle={Proceedings of the IEEE Conference on Computer Vision and Pattern Recognition},
  pages={8494--8502},
  year={2018}
}

@article{wang2024karma,
  title={Karma: Augmenting embodied ai agents with long-and-short term memory systems},
  author={Wang, Zixuan and Yu, Bo and Zhao, Junzhe and Sun, Wenhao and Hou, Sai and Liang, Shuai and Hu, Xing and Han, Yinhe and Gan, Yiming},
  journal={arXiv preprint arXiv:2409.14908},
  year={2024}
}

@inproceedings{yao2023react,
  title={React: Synergizing reasoning and acting in language models},
  author={Yao, Shunyu and Zhao, Jeffrey and Yu, Dian and Du, Nan and Shafran, Izhak and Narasimhan, Karthik and Cao, Yuan},
  booktitle={International Conference on Learning Representations (ICLR)},
  year={2023}
}

@article{kolve2017ai2thor,
  title = {AI2-THOR: An Interactive 3D Environment for Visual AI},
  author = {Kolve, Eric and Mottaghi, Roozbeh and Han, Winson and VanderBilt, Eli and Weihs, Luca and Herrasti, Alvaro and Deitke, Matt and Ehsani, Kiana and Gordon, Daniel and Zhu, Yuke and Kembhavi, Aniruddha and Gupta, Abhinav and Farhadi, Ali},
  journal = {arXiv preprint arXiv:1712.05474},
  year = {2017},
  url = {https://arxiv.org/abs/1712.05474},
  eprint = {1712.05474},
  archivePrefix = {arXiv},
  primaryClass = {cs.CV}
}

@inproceedings{deitke2022procthor,
  title = {ProcTHOR: Large-Scale Embodied AI Using Procedural Generation},
  author = {Deitke, Matt and VanderBilt, Eli and Herrasti, Alvaro and Weihs, Luca and Ehsani, Kiana and Salvador, Jordi and Han, Winson and Kolve, Eric and Kembhavi, Aniruddha and Mottaghi, Roozbeh},
  booktitle = {Advances in Neural Information Processing Systems},
  year = {2022},
  url = {https://arxiv.org/abs/2206.06994},
  eprint = {2206.06994},
  archivePrefix = {arXiv},
  primaryClass = {cs.CV}
}

@inproceedings{szot2021habitat2,
  title = {Habitat 2.0: Training Home Assistants to Rearrange their Habitat},
  author = {Szot, Andrew and Clegg, Alexander and Undersander, Eric and Wijmans, Erik and Zhao, Yili and Turner, John and Maestre, Noah and Mukadam, Mustafa and Chaplot, Devendra and Maksymets, Oleksandr and Gokaslan, Aaron and Vondrus, Vladimir and Dharur, Sameer and Meier, Franziska and Galuba, Wojciech and Chang, Angel and Kira, Zsolt and Koltun, Vladlen and Malik, Jitendra and Savva, Manolis and Batra, Dhruv},
  booktitle = {Advances in Neural Information Processing Systems},
  year = {2021},
  url = {https://arxiv.org/abs/2106.14405},
  eprint = {2106.14405},
  archivePrefix = {arXiv},
  primaryClass = {cs.CV}
}

@article{li2024behavior1k,
  title = {BEHAVIOR-1K: A Human-Centered, Embodied AI Benchmark with 1,000 Everyday Activities and Realistic Simulation},
  author = {Li, Chengshu and Zhang, Ruohan and Wong, Josiah and Gokmen, Cem and Srivastava, Sanjana and Mart{\'i}n-Mart{\'i}n, Roberto and Wang, Chen and Levine, Gabrael and Ai, Wensi and Martinez, Benjamin and Yin, Hang and Lingelbach, Michael and Hwang, Minjune and Hiranaka, Ayano and Garlanka, Sujay and Aydin, Arman and Lee, Sharon and Sun, Jiankai and Anvari, Mona and Sharma, Manasi and Bansal, Dhruva and Hunter, Samuel and Kim, Kyu-Young and Lou, Alan and Matthews, Caleb R. and Villa-Renteria, Ivan and Tang, Jerry Huayang and Tang, Claire and Xia, Fei and Li, Yunzhu and Savarese, Silvio and Gweon, Hyowon and Liu, C. Karen and Wu, Jiajun and Fei-Fei, Li},
  journal = {arXiv preprint arXiv:2403.09227},
  year = {2024},
  url = {https://arxiv.org/abs/2403.09227},
  eprint = {2403.09227},
  archivePrefix = {arXiv},
  primaryClass = {cs.RO}
}

@inproceedings{shridhar2020alfred,
  title = {ALFRED: A Benchmark for Interpreting Grounded Instructions for Everyday Tasks},
  author = {Shridhar, Mohit and Thomason, Jesse and Gordon, Daniel and Bisk, Yonatan and Han, Winson and Mottaghi, Roozbeh and Zettlemoyer, Luke and Fox, Dieter},
  booktitle = {Proceedings of the IEEE/CVF Conference on Computer Vision and Pattern Recognition},
  year = {2020},
  url = {https://arxiv.org/abs/1912.01734},
  eprint = {1912.01734},
  archivePrefix = {arXiv},
  primaryClass = {cs.CL}
}

@inproceedings{shridhar2020alfworld,
  title = {ALFWorld: Aligning Text and Embodied Environments for Interactive Learning},
  author = {Shridhar, Mohit and Yuan, Xingdi and C{\^o}t{\'e}, Marc-Alexandre and Bisk, Yonatan and Trischler, Adam and Hausknecht, Matthew},
  booktitle = {International Conference on Learning Representations},
  year = {2021},
  url = {https://arxiv.org/abs/2010.03768},
  eprint = {2010.03768},
  archivePrefix = {arXiv},
  primaryClass = {cs.CL}
}

@inproceedings{padmakumar2021teach,
  title = {TEACh: Task-driven Embodied Agents that Chat},
  author = {Padmakumar, Aishwarya and Thomason, Jesse and Shrivastava, Ayush and Lange, Patrick and Narayan-Chen, Anjali and Gella, Spandana and Piramuthu, Robinson and Tur, Gokhan and Hakkani-Tur, Dilek},
  booktitle = {Proceedings of the AAAI Conference on Artificial Intelligence},
  year = {2022},
  url = {https://arxiv.org/abs/2110.00534},
  eprint = {2110.00534},
  archivePrefix = {arXiv},
  primaryClass = {cs.CL}
}

@inproceedings{puig2020watchandhelp,
  title = {Watch-And-Help: A Challenge for Social Perception and Human-AI Collaboration},
  author = {Puig, Xavier and Shu, Tianmin and Li, Shuang and Wang, Zilin and Liao, Yuan-Hong and Tenenbaum, Joshua B. and Fidler, Sanja and Torralba, Antonio},
  booktitle = {International Conference on Learning Representations},
  year = {2021},
  url = {https://arxiv.org/abs/2010.09890},
  eprint = {2010.09890},
  archivePrefix = {arXiv},
  primaryClass = {cs.AI}
}

@article{chang2024partnr,
  title = {PARTNR: A Benchmark for Planning and Reasoning in Embodied Multi-agent Tasks},
  author = {Chang, Matthew and others},
  journal = {arXiv preprint arXiv:2411.00081},
  year = {2024},
  url = {https://arxiv.org/abs/2411.00081},
  eprint = {2411.00081},
  archivePrefix = {arXiv},
  primaryClass = {cs.AI}
}

@article{yadav2025findingdory,
  title = {FindingDory: A Benchmark to Evaluate Memory in Embodied Agents},
  author = {Yadav, Karmesh and others},
  journal = {arXiv preprint arXiv:2506.15635},
  year = {2025},
  url = {https://arxiv.org/abs/2506.15635},
  eprint = {2506.15635},
  archivePrefix = {arXiv},
  primaryClass = {cs.AI}
}

@article{hu2025threedllmmem,
  title = {3DLLM-Mem: Long-Term Spatial-Temporal Memory for Embodied 3D Large Language Model},
  author = {Hu, Wenbo and Hong, Yining and Wang, Yanjun and Gao, Leison and Wei, Zibu and Yao, Xingcheng and Peng, Nanyun and Bitton, Yonatan and Szpektor, Idan and Chang, Kai-Wei},
  journal = {arXiv preprint arXiv:2505.22657},
  year = {2025},
  url = {https://arxiv.org/abs/2505.22657},
  eprint = {2505.22657},
  archivePrefix = {arXiv},
  primaryClass = {cs.AI}
}

@article{zhou2024hazard,
  title = {HAZARD Challenge: Embodied Decision Making in Dynamically Changing Environments},
  author = {Zhou, Qinhong and Chen, Sunli and Wang, Yisong and Xu, Haozhe and Du, Weihua and Zhang, Hongxin and Du, Yilun and Tenenbaum, Joshua B. and Gan, Chuang},
  journal = {arXiv preprint arXiv:2401.12975},
  year = {2024},
  url = {https://arxiv.org/abs/2401.12975},
  eprint = {2401.12975},
  archivePrefix = {arXiv},
  primaryClass = {cs.AI}
}

@article{gonzalezpumariega2025robotouille,
  title = {Robotouille: An Asynchronous Planning Benchmark for LLM Agents},
  author = {Gonzalez-Pumariega, Gonzalo and Yean, Leong Su and Sunkara, Neha and Choudhury, Sanjiban},
  journal = {arXiv preprint arXiv:2502.05227},
  year = {2025},
  url = {https://arxiv.org/abs/2502.05227},
  eprint = {2502.05227},
  archivePrefix = {arXiv},
  primaryClass = {cs.AI}
}

@article{zhang2024etplanbench,
  title = {ET-Plan-Bench: Embodied Task-level Planning Benchmark Towards Spatial-Temporal Cognition with Foundation Models},
  author = {Zhang, Lingfeng and Wang, Yuening and Gu, Hongjian and Hamidizadeh, Atia and Zhang, Zhanguang and Liu, Yuecheng and Wang, Yutong and Bravo, David Gamaliel Arcos and Dong, Junyi and Zhou, Shunbo and Cao, Tongtong and Quan, Xingyue and Zhuang, Yuzheng and Zhang, Yingxue and Hao, Jianye},
  journal = {arXiv preprint arXiv:2410.14682},
  year = {2024},
  url = {https://arxiv.org/abs/2410.14682},
  eprint = {2410.14682},
  archivePrefix = {arXiv},
  primaryClass = {cs.AI}
}

@article{zhu2026longact,
  title = {When Robots Do the Chores: A Benchmark and Agent for Long-Horizon Household Task Execution},
  author = {Zhu, Zilin and Guo, Longteng and Mei, Yanghong and Pang, Bowen and Zhang, Zongxun and He, Xingjian and Ji, Ruyi and Liu, Jing},
  journal = {arXiv preprint arXiv:2605.14504},
  year = {2026},
  url = {https://arxiv.org/abs/2605.14504},
  eprint = {2605.14504},
  archivePrefix = {arXiv},
  primaryClass = {cs.RO}
}

@inproceedings{ahn2022saycan,
  title = {Do As I Can, Not As I Say: Grounding Language in Robotic Affordances},
  author = {Ahn, Michael and Brohan, Anthony and Brown, Noah and Chebotar, Yevgen and Cortes, Omar and David, Byron and Finn, Chelsea and Fu, Chuyuan and Gopalakrishnan, Keerthana and Hausman, Karol and Herzog, Alex and Ho, Daniel and Hsu, Jasmine and Ibarz, Julian and Ichter, Brian and Irpan, Alex and Jang, Eric and Ruano, Rosario Jauregui and Jeffrey, Kyle and Jesmonth, Sally and Joshi, Nikhil J. and Julian, Ryan and Kalashnikov, Dmitry and Kuang, Yuheng and Lee, Kuang-Huei and Levine, Sergey and Lu, Yao and Luu, Linda and Parada, Carolina and Pastor, Peter and Quiambao, Jornell and Rao, Kanishka and Rettinghouse, Jarek and Reyes, Diego and Sermanet, Pierre and Sievers, Nicolas and Tan, Clayton and Toshev, Alexander and Vanhoucke, Vincent and Xia, Fei and Xiao, Ted and Xu, Peng and Xu, Sichun and Yan, Mengyuan and Zeng, Andy},
  booktitle = {Conference on Robot Learning},
  year = {2022},
  url = {https://arxiv.org/abs/2204.01691},
  eprint = {2204.01691},
  archivePrefix = {arXiv},
  primaryClass = {cs.RO}
}

@article{huang2022inner,
  title = {Inner Monologue: Embodied Reasoning through Planning with Language Models},
  author = {Huang, Wenlong and Xia, Fei and Xiao, Ted and Chan, Harris and Liang, Jacky and Florence, Pete and Zeng, Andy and Tompson, Jonathan and Mordatch, Igor and Chebotar, Yevgen and Sermanet, Pierre and Brown, Noah and Jackson, Tomas and Luu, Linda and Levine, Sergey and Hausman, Karol and Ichter, Brian},
  journal = {arXiv preprint arXiv:2207.05608},
  year = {2022},
  url = {https://arxiv.org/abs/2207.05608},
  eprint = {2207.05608},
  archivePrefix = {arXiv},
  primaryClass = {cs.RO}
}

@article{rana2023sayplan,
  title = {SayPlan: Grounding Large Language Models using 3D Scene Graphs for Scalable Robot Task Planning},
  author = {Rana, Krishan and Haviland, Jesse and Garg, Sourav and Abou-Chakra, Jad and Reid, Ian and Suenderhauf, Niko},
  journal = {arXiv preprint arXiv:2307.06135},
  year = {2023},
  url = {https://arxiv.org/abs/2307.06135},
  eprint = {2307.06135},
  archivePrefix = {arXiv},
  primaryClass = {cs.RO}
}

@article{birr2024autogptp,
  title = {AutoGPT+P: Affordance-based Task Planning with Large Language Models},
  author = {Birr, Timo and Pohl, Christoph and Younes, Abdelrahman and Asfour, Tamim},
  journal = {arXiv preprint arXiv:2402.10778},
  year = {2024},
  url = {https://arxiv.org/abs/2402.10778},
  eprint = {2402.10778},
  archivePrefix = {arXiv},
  primaryClass = {cs.RO}
}

@article{onishchenko2026lookplangraph,
  title = {Lookplangraph: Embodied instruction following method with VLM graph augmentation},
  author = {Onishchenko, Anatoly O and Kovalev, Alexey K and Panov, Aleksandr I},
  journal = {IEEE Robotics and Automation Letters},
  year = {2026},
  publisher = {IEEE}
}

@article{chhikara2025mem0,
  title = {Mem0: Building Production-Ready AI Agents with Scalable Long-Term Memory},
  author = {Chhikara, Prateek and Khant, Dev and Aryan, Saket and Singh, Taranjeet and Yadav, Deshraj},
  journal = {arXiv preprint arXiv:2504.19413},
  year = {2025},
  url = {https://arxiv.org/abs/2504.19413},
  eprint = {2504.19413},
  archivePrefix = {arXiv},
  primaryClass = {cs.AI}
}

@inproceedings{kwon2025memento,
  title = {Embodied Agents Meet Personalization: Investigating Challenges and Solutions Through the Lens of Memory Utilization},
  author = {Kwon, Taeyoon and Choi, Dongwook and Kim, Hyojun and Kim, Sunghwan and Moon, Seungjun and Kwak, Beong-woo and Huang, Kuan-Hao and Yeo, Jinyoung},
  booktitle = {International Conference on Learning Representations},
  year = {2026},
  url = {https://proceedings.iclr.cc/paper_files/paper/2026/hash/08f805247677d42eac83664ccf9ef3ef-Abstract-Conference.html}
}

@inproceedings{xu2025amem,
  title = {A-Mem: Agentic Memory for LLM Agents},
  author = {Xu, Wujiang and Liang, Zujie and Mei, Kai and Gao, Hang and Tan, Juntao and Zhang, Yongfeng},
  booktitle = {Advances in Neural Information Processing Systems},
  volume = {38},
  year = {2025},
  url = {https://proceedings.neurips.cc/paper_files/paper/2025/hash/19909c36f51abc4856b4560aff3d36d6-Abstract-Conference.html}
}

@article{zhang2026worldlines,
  title = {WorldLines: Benchmarking and Modeling Long-Horizon Stateful Embodied Agents},
  author = {Zhang, Yehang and Su, Jianchong and Huang, Haojian and Chang, Yifan and Zhou, Tianhao and Xu, Xinli and Xu, Yingjie and Li, Yinchuan and Li, Zexi and Chen, Ying-Cong},
  journal = {arXiv preprint arXiv:2606.18847},
  year = {2026},
  url = {https://arxiv.org/abs/2606.18847},
  eprint = {2606.18847},
  archivePrefix = {arXiv},
  primaryClass = {cs.AI}
}

@inproceedings{zhao2025evoempirbench,
  title = {EvoEmpirBench: Dynamic Spatial Reasoning with Agent-ExpVer},
  author = {Zhao, Pukun and Wang, Longxiang and Wang, Miaowei and Chen, Chen and Zhou, Fanqing and Huang, Haojian},
  booktitle = {Proceedings of the AAAI Conference on Artificial Intelligence},
  volume = {40},
  pages = {36564--36572},
  year = {2026},
  doi = {10.1609/aaai.v40i43.40979},
  url = {https://doi.org/10.1609/aaai.v40i43.40979}
}

@article{intelligence2025pi_,
  title = {$\pi_{0.5}$: a Vision-Language-Action Model with Open-World Generalization},
  author = {{Physical Intelligence} and Black, Kevin and Brown, Noah and Darpinian, James and Dhabalia, Karan and Driess, Danny and Esmail, Adnan and Equi, Michael and Finn, Chelsea and Fusai, Niccolo and others},
  journal = {arXiv preprint arXiv:2504.16054},
  year = {2025}
}

@inproceedings{shi2025hi,
  title = {Hi Robot: Open-Ended Instruction Following with Hierarchical Vision-Language-Action Models},
  author = {Shi, Lucy Xiaoyang and Ichter, Brian and Equi, Michael and Ke, Liyiming and Pertsch, Karl and Vuong, Quan and Tanner, James and Walling, Anna and Wang, Haohuan and Fusai, Niccolo and others},
  booktitle = {Proceedings of the 42nd International Conference on Machine Learning},
  year = {2025}
}

@inproceedings{belkhale2024rt,
  title = {{RT-H}: Action Hierarchies Using Language},
  author = {Belkhale, Suneel and Ding, Tianli and Xiao, Ted and Sermanet, Pierre and Vuong, Quan and Tompson, Jonathan and Chebotar, Yevgen and Dwibedi, Debidatta and Sadigh, Dorsa},
  booktitle = {Robotics: Science and Systems},
  year = {2024}
}

@article{song2025hume,
  title = {Hume: Introducing System-2 Thinking in Visual-Language-Action Model},
  author = {Song, Haoming and Qu, Delin and Yao, Yuanqi and Chen, Qizhi and Lv, Qi and Tang, Yiwen and Shi, Modi and Ren, Guanghui and Yao, Maoqing and Zhao, Bin and Wang, Dong and Li, Xuelong},
  journal = {arXiv preprint arXiv:2505.21432},
  year = {2025}
}

@article{kovalev2022application,
  title = {Application of pretrained large language models in embodied artificial intelligence},
  author = {Kovalev, Aleksei Konstantinovich and Panov, Aleksandr Igorevich},
  journal = {Doklady Mathematics},
  volume = {106},
  number = {Suppl 1},
  pages = {S85--S90},
  year = {2022},
  doi = {10.1134/S1064562422060138}
}

@inproceedings{sarkisyan2023evaluation,
  title = {Evaluation of pretrained large language models in embodied planning tasks},
  author = {Sarkisyan, Christina and Korchemnyi, Alexandr and Kovalev, Alexey K and Panov, Aleksandr I},
  booktitle = {International Conference on Artificial General Intelligence},
  pages = {222--232},
  year = {2023},
  organization = {Springer}
}

@inproceedings{grigorev2024common,
  title = {Common sense plan verification with large language models},
  author = {Grigorev, Danil S and Kovalev, Alexey K and Panov, Aleksandr I},
  booktitle = {International Conference on Hybrid Artificial Intelligence Systems},
  pages = {224--236},
  year = {2024},
  organization = {Springer}
}

@inproceedings{grigorev2025verifyllm,
  title = {{VerifyLLM}: {LLM}-based pre-execution task plan verification for robots},
  author = {Grigorev, Danil S and Kovalev, Alexey K and Panov, Aleksandr I},
  booktitle = {2025 IEEE/RSJ International Conference on Intelligent Robots and Systems (IROS)},
  pages = {18489--18496},
  year = {2025},
  organization = {IEEE}
}

@article{yudin2026scene,
  title = {Scene graph-driven reasoning for action planning of humanoid robot},
  author = {Yudin, Dmitry and Lazarev, Alexander and Bakaeva, Eva and Kochetkova, Angelika and Kovalev, Alexey and Panov, Aleksandr},
  journal = {Engineering Applications of Artificial Intelligence},
  volume = {169},
  pages = {114150},
  year = {2026},
  publisher = {Elsevier}
}

@inproceedings{petrova2026steering,
  title = {Steering Large Language Models Toward Clarification through Sparse Autoencoders},
  author = {Petrova, Alisa and Kovalev, Alexey},
  booktitle = {Agentic AI in the Wild: From Hallucinations to Reliable Autonomy},
  year = {2026}
}

@inproceedings{ivanova2025ambik,
  title = {{AmbiK}: Dataset of ambiguous tasks in kitchen environment},
  author = {Ivanova, Anastasia and Eva, Bakaeva and Volovikova, Zoya and Kovalev, Alexey and Panov, Aleksandr},
  booktitle = {Proceedings of the 63rd Annual Meeting of the Association for Computational Linguistics (Volume 1: Long Papers)},
  pages = {33216--33241},
  year = {2025}
}

@article{kachaev2025mind,
  title = {Mind and motion aligned: a joint evaluation {ISAACSIM} benchmark for task planning and low-level policies in mobile manipulation},
  author = {Kachaev, NE and Spiridonov, Andrei N and Gorodetsk, AS and Muravyev, KF and Oskolkov, Nikita S and Narendra, Aditya and Shakhuro, Vladislav Igorevich and Makarov, Dmitrii Aleksandrovich and Panov, Aleksandr Igorevich and Fedotova, Polina D and others},
  journal = {Doklady Mathematics},
  volume = {112},
  number = {2},
  pages = {400--408},
  year = {2025},
  doi = {10.1134/S1064562425700450}
}

@inproceedings{korchemnyi2026help,
  title = {{HELP}: Hierarchical Embodied Language Planner for Household Tasks},
  author = {Korchemnyi, Alexandr and Onishchenko, Anatoly and Bakaeva, Eva and Kovalev, Alexey and Panov, Aleksandr},
  booktitle = {International Conference on Interactive Collaborative Robotics},
  pages = {62--77},
  year = {2026},
  organization = {Springer}
}

@article{lin2025onetwovla,
  title = {{OneTwoVLA}: A Unified Vision-Language-Action Model with Adaptive Reasoning},
  author = {Lin, Fanqi and Nai, Ruiqian and Hu, Yingdong and You, Jiacheng and Zhao, Junming and Gao, Yang},
  journal = {arXiv preprint arXiv:2505.11917},
  year = {2025}
}

@article{team2025gemini,
  title = {Gemini Robotics 1.5: Pushing the Frontier of Generalist Robots with Advanced Embodied Reasoning, Thinking, and Motion Transfer},
  author = {{Gemini Robotics Team}},
  journal = {arXiv preprint arXiv:2510.03342},
  year = {2025}
}

\clearpage
\appendix

\section{State representation and observation}
\label{sec:appendix-state}
\label{sec:appendix-obs}

\begin{figure*}[t]
    \centering
    \includegraphics[
        width=\textwidth,
        keepaspectratio
    ]{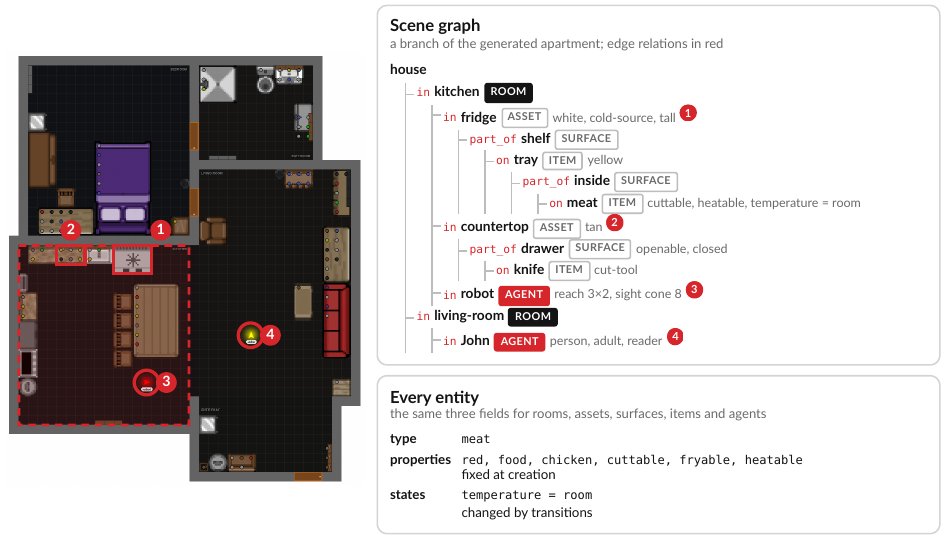}
    \caption{Scene representation of LivingGrid. A state couples a discrete
    grid placement with a semantic scene graph over typed entities. The numbered
    entities in the render are the ones in the graph branch on the right.}
    \label{fig:livgrid-state}
\end{figure*}

\paragraph{State representation.}
LivingGrid uses a regular grid as a deliberately simplified model of indoor space, reducing room shape, object footprint, distance, reachability, and collision to discrete cells. Over this grid we add a semantic layer in which every entity is described by three fields: a \emph{type}, a set of \emph{properties}, and a dictionary of \emph{states}. The type is a single string such as \texttt{apple} or \texttt{fridge}. Properties are an open-ended list of strings that attach stable semantics to the entity at creation time, for example \texttt{red}, \texttt{cuttable}, or \texttt{half}. States are an open-ended key-value dictionary that can change during simulation, for example whether a fridge is open, whether a lamp is powered, or whether a plate is dirty.

The scene graph combines these spatial and semantic views: its edges encode placement relations such as \emph{on} and \emph{inside}, and its main node classes are rooms, assets, items, surfaces, and agents. Rooms are physical regions of the grid. Assets are stationary objects such as furniture: they occupy grid cells and carry the same semantic fields as other entities. Items are movable objects that the agent can pick up, carry, and place, changing both their semantic parent in the graph and, when placed on the floor, their grid position. Agents are embodied actors with poses in the grid and inventories in the graph. Surfaces are semantic placement spaces attached to rooms, assets, or items: the top of a table, the inside of a drawer, a shelf in a cabinet, or the inside of a lunchbox. Because items can themselves own surfaces, the graph supports matryoshka-like containment: an apple can be inside a lunchbox, the lunchbox can be on a counter, and the counter can stand in the kitchen.

\paragraph{Observation snapshot.}
At each decision step the robot receives a JSON object with five top-level
blocks: \texttt{time}, \texttt{layout}, \texttt{agents}, \texttt{events}, and
\texttt{feedback}. The \texttt{time} block reports the current simulated day,
hour, minute, and second. The \texttt{layout} block lists rooms; each room
carries a bounding box and the furniture inside it. Each furniture entry
exposes its reachable surfaces, and each surface lists the items currently on
or inside it. Contents nested behind a closed container are hidden until the
container is opened. The \texttt{agents} block lists all agents (self first),
each with its name, type (\texttt{robot} or \texttt{human}), facing
direction, inventory, and current room; the robot entry additionally carries
its grid position and a \texttt{front\us view} of people, furniture, surfaces,
and items reachable through its $3 \times 2$ interaction window. The
\texttt{events} block lists transitions produced in the current tick (with
hidden bookkeeping events such as motion filtered out), and \texttt{feedback}
echoes the textual outcome of the previous action.

Every entity is rendered as a contextual label derived from its type, state
qualifiers (e.g.\ \texttt{open}, \texttt{powered}), and visible properties.
Identical siblings inside the same parent scope are disambiguated by a
\texttt{-N} suffix (\texttt{red\us apple-2}), and the agent may refer to an
entity by any contiguous suffix of its ancestor chain (e.g.\ either
\texttt{red\us apple-2} or \texttt{kitchen\us table\us tabletop\us red\us apple-2}).

An example observation snapshot is given in Figure~\ref{fig:obs-example}.

\begin{figure*}[t]
\small
\begin{Verbatim}[breaklines=true,breakanywhere=true,fontsize=\scriptsize]
{
  "time": {"day": 1, "hour": 8, "minute": 30, "second": 0},
  "layout": {
    "kitchen": {
      "bbox": [0, 0, 9, 7],
      "furniture": [
        {"type": "fridge", "bbox": [1, 1, 2, 2], "surfaces": []},
        {"type": "table",  "bbox": [4, 3, 6, 5],
         "surfaces": [
           {"type": "tabletop",
            "on": [{"type": "red_apple"}, {"type": "mug"}]}]}]}},
  "agents": [
    {"name": "Robot", "type": "robot", "direction": "E", "room": "kitchen",
     "inventory": [], "is_self": true, "position": [3, 4],
     "front_view": {"people": [], "furniture": ["table"],
                    "surfaces": ["tabletop"], "items": ["red_apple", "mug"]}},
    {"name": "Alice", "type": "human", "direction": "S", "room": "living-room",
     "inventory": [], "activity": "reading"}],
  "events": [
    {"type": "say", "agent": "Alice", "text": "Bring me the mug, please."}],
  "feedback": {}
}
\end{Verbatim}
\caption{Example observation snapshot delivered to the robot at a single decision tick.}
\label{fig:obs-example}
\end{figure*}

\section{Action signatures}
\label{sec:appendix-actions}

The robot replies with a JSON object whose \texttt{type} field selects the
verb; remaining fields supply its arguments. Targets are descriptive labels
resolved against the contextual aliases used in the observation. If a
descriptor matches zero or multiple reachable entities the action is rejected
with a textual reason and counted against executability.

Each verb stands for a low-level skill the planner invokes but does not
implement: the robot acts only on what is reachable through its $3 \times 2$
interaction window, and the environment answers with a textual outcome rather
than a controller trace. The contract exposes 17 verbs:
\begin{itemize}\itemsep1pt\parskip0pt
  \item \texttt{wait}, \texttt{move\us forward}, \texttt{turn\us left}, \texttt{turn\us right}: no arguments.
  \item \texttt{go\us to(target)}: navigate to a room, furniture, or another agent (by name). Rooms resolve first, so \texttt{go\us to(office)} is about the office rooms and not the furniture inside them.
  \item \texttt{pickup(target)}: pick up a reachable item.
  \item \texttt{place(target,\ on|in=owner)}: place a held \texttt{target} item on or inside a reachable surface or open container; the relation can also be passed explicitly as \texttt{relation}.
  \item \texttt{open(target)}, \texttt{close(target)}: toggle a reachable openable furniture, item, or surface.
  \item \texttt{turn\us on(target)}, \texttt{turn\us off(target)}: toggle a powered furniture or item.
  \item \texttt{cut(target)}, \texttt{pour(target)}, \texttt{rub(target)}: state-changing manipulations applied to a reachable item, each requiring the matching tool in hand: a \texttt{cut-tool}, something \texttt{pourable}, a soaped \texttt{scrub-tool}. Washing is \texttt{rub} with a sponge the agent has first poured soap onto.
  \item \texttt{inspect(target)}: examine a reachable item for a few seconds to read its label.
  \item \texttt{fill(target)}: draw liquid into an empty held container. The target is the \emph{source}, a tap, a water cooler, or a bottle carrying \texttt{source:<liquid>}, not the vessel being filled.
  \item \texttt{give(target,\ to=name)}: hand a held item to another agent by name.
\end{itemize}
Rejections carry one of seven contractual reasons: \texttt{not\us understood}
(malformed JSON, unknown verb, missing field), \texttt{target\us not\us found},
\texttt{ambiguous} (the address matched several candidates),
\texttt{not\us reachable} (perceivable but outside the interaction window), and
\texttt{precondition\us failed} (addressed and reachable, but the transition
refused), \texttt{blocked} (a body stands in the way), and \texttt{hands\us full}
(the action needs a free hand). Only the code is contractual; the accompanying message is its
human-readable shadow, and states an observable fact rather than a remedy,
since prescribing the next step would be planning on the environment's behalf.

\paragraph{Example.}
Pick up the mug seen in the observation above, walk to Alice, and hand it over:
\begin{Verbatim}[breaklines=true,breakanywhere=true,fontsize=\scriptsize]
{"type": "pickup", "target": "mug"}
{"type": "go_to", "target": "Alice"}
{"type": "give", "target": "mug",
                 "to": "Alice"}
\end{Verbatim}

\paragraph{Agent actions and intents.}
Beyond the robot contract above, every embodied agent in CapabilityBench shares the same 30 primitive actions: the 16 primitives of the robot contract (its 17 verbs less \texttt{go\us to}, which is an intent rather than a primitive) plus fourteen the benchmark withholds from the robot. Those fourteen are \texttt{say}; \texttt{occupy} and \texttt{vacate}, which move a body onto and off a station such as a chair seat, a mattress, or a shower tray; \texttt{use}, which drives every sustained activity; \texttt{eat} and \texttt{drink}; \texttt{crack}, \texttt{peel}, \texttt{slice}, \texttt{scoop}, \texttt{sprinkle}, and \texttt{sweep}, which prepare and serve food; and \texttt{arrive}/\texttt{leave}, by which an agent enters or exits the scene. To simplify semantic control, agents can also carry externally assigned intents. An intent is a high-level command such as \texttt{go\us to(kitchen)} or \texttt{pickup(mug)}, served by an extensible state-machine handler that uses simulator-side ground-truth state to emit the next primitive action needed under the current world configuration. To simulate communication, \texttt{say} temporarily writes a message with its sender, text, and time into the environment state, so instructions and updates are delivered inside the simulated world rather than through an external dialogue channel. An agent acts through a $3 \times 2$ window in front of it: transitions use this window as part of their applicability condition, so a pickup, for example, works only if the target item is reachable through the scene graph from an entity in the interaction window.

\paragraph{Transitions.}
A transition is a state-dependent rule that checks whether it is applicable, mutates the environment or the states of entities, and records the resulting event. Within each tick, agent transitions are applied first, followed by world transitions, matching the factorization $T = T_{\mathrm{world}} \circ T_{\mathrm{agents}}$ of Eq.~\eqref{eq:transition}. Because the robot is the only agent under control, $T_{\mathrm{agents}}$ factors further into $T_{\mathrm{self}}$ (the robot's action) and $T_{\mathrm{others}}$ (the human agents), giving $T = T_{\mathrm{world}} \circ T_{\mathrm{others}} \circ T_{\mathrm{self}}$, so the world advances at every tick regardless of the robot's action.

Transitions come in two kinds. An \emph{instantaneous} transition resolves
within the tick that submits it. A \emph{process} spans several ticks: it
records its progress in the acting agent's states, and the agent re-submits the
same action until the process reports completion, so manipulation costs
simulated time rather than being free. CapabilityBench uses 57 transitions
in four groups:

\begin{itemize}\itemsep1pt\parskip0pt
  \item \emph{Agent, instantaneous} (12): \texttt{wait}, \texttt{move\us forward}, \texttt{turn\us left}, \texttt{turn\us right}, \texttt{occupy}, \texttt{vacate}, \texttt{give}, \texttt{say}, \texttt{turn\us on}, \texttt{turn\us off}, and \texttt{arrive}/\texttt{leave} (an agent entering or exiting the scene).
  \item \emph{Agent, durative} (20): \texttt{picking}, \texttt{placing}, \texttt{opening}, \texttt{closing}, \texttt{cutting}, \texttt{slicing}, \texttt{peeling}, \texttt{cracking}, \texttt{filling}, \texttt{inspecting}, \texttt{eating}, \texttt{drinking}, \texttt{rubbing}, \texttt{scooping}, \texttt{sprinkling}, \texttt{sweeping}, and four transitions behind the verb \texttt{pour}: \texttt{pouring} a liquid into an empty vessel, \texttt{coating} an item with soap or oil, \texttt{watering} a plant, and \texttt{pouring\us loose} a dry substance out of its pack.
  \item \emph{Activities} (13): sustained bodily occupations, all driven by the verb \texttt{use} against a target carrying an \texttt{activity:<name>} property, which also fixes the duration (Table~\ref{tab:activities}). The mechanic deliberately produces only an \texttt{activity\us finished} event; occupations with physical effects are modelled as separate mechanics rather than as activity parameters.
  \item \emph{World} (12): cooking processes, \texttt{baking}, \texttt{frying}, \texttt{toasting}, \texttt{boiling} (a vessel of liquid on heat brought to the boil), and \texttt{brewing} (an ingredient steeping in hot water); appliance cycles, \texttt{dishwasher\us cycle}, \texttt{print\us cycle}, and \texttt{humidifier\us running} (a powered humidifier drawing down its tank); and slow changes of state, \texttt{soil\us drying} (a potted plant drying out between waterings), \texttt{soiling} (a clean dish turning dirty under cooked food), \texttt{soap\us decay} (a soap coating wearing off), and \texttt{temperature}, which heats or cools items over time, warming a \texttt{heatable} item inside a powered appliance and, past a threshold, burning it. The environment also advances the clock by one second per tick.
\end{itemize}

\begin{table}[t]
\centering\small
\begin{tabular}{lr@{\qquad}lr}
\toprule
\textbf{Activity} & \textbf{Dur.} & \textbf{Activity} & \textbf{Dur.} \\
\midrule
\texttt{brushing}   & 2\,min  & \texttt{shopping}   & 20\,min \\
\texttt{binning}    & 4\,min  & \texttt{playing}    & 30\,min \\
\texttt{showering}  & 10\,min & \texttt{discussing} & 30\,min \\
\texttt{soldering}  & 10\,min & \texttt{studying}   & 30\,min \\
\texttt{reading}    & 20\,min & \texttt{watching}   & 45\,min \\
\texttt{sketching}  & 20\,min & \texttt{sleeping}   & 6\,h \\
\texttt{knitting}   & 20\,min & & \\
\bottomrule
\end{tabular}
\caption{The 13 activities and their durations. A new occupation requires one catalogue property and one activity entry.}
\label{tab:activities}
\end{table}

Adding a new verb, activity, or world process means registering a new transition rather than changing the simulator loop.

\section{Layout generation}
\label{sec:appendix-configs}

\paragraph{Generation pipeline.}
LivingGrid generates scenes from YAML configuration files rather than fixed maps. A configuration defines the asset/item/surface catalogue, room templates, and a house template with room proportions and connectivity. The generator samples room sizes, places rooms to satisfy the adjacency graph, and places furniture under footprint and approachability constraints. Floor furniture uses a wall-walk procedure: the generator walks along the interior wall path, tries candidate assets against oriented footprint, free-side, and front-clearance constraints, and reserves occupied and approach cells. It then fills the home from a declarative inventory, about 200 household and 60 office entries, each keyed by an optional room, optional property modifiers, and an item type, so that \texttt{kitchen\us waffle\us towel} denotes a \texttt{towel} carrying the property \texttt{waffle} and placed in a kitchen, and each carrying a minimum and maximum count sampled per scene. An allowed-object list is never itself a request to spawn: together with the surface capacity and its \texttt{on} or \texttt{in} interaction mode it constrains only where a sampled item may come to rest, and an entry without a room modifier goes anywhere those constraints permit. Clothing and personal effects are absent from the inventory by design, since personas bring their own. Agents are then initialised, and the props a scenario declares are staged on top of the already populated home. The result is a filled, configurable, traversable layout; a random seed fixes the sampled world for reproducibility.

\paragraph{Configuration examples.}

LivingGrid scenes are assembled from small YAML configuration files. The examples below show representative fragments for a house template, a room template, and the object catalog.

\paragraph{House template.}
\begin{Verbatim}[breaklines=true,breakanywhere=true,fontsize=\scriptsize]
grid:
  rows: 70
  cols: 70
rooms:
  - name: kitchen
    relative_size: 0.13
    width_to_height_ratio: 1.0
  - name: living-room
    relative_size: 0.15
    width_to_height_ratio: 2.0
  - name: bedroom
    relative_size: 0.15
    width_to_height_ratio: 1.0
connections:
  - rooms: [kitchen, living-room]
    no_wall: false
  - rooms: [living-room, bedroom]
    no_wall: false
\end{Verbatim}

\paragraph{Room template.}
\begin{Verbatim}[breaklines=true,breakanywhere=true,fontsize=\scriptsize]
room_type: kitchen
assets_required:
  - asset_type: table
    count: 1
  - asset_type: sink
    count: 1
  - asset_type: chair
    count: 4
  - asset_type: fridge
    count: 1
  - asset_type: countertop
    count: 2
assets_optional: []
\end{Verbatim}

\paragraph{Catalog fragments.}
\begin{Verbatim}[breaklines=true,breakanywhere=true,fontsize=\scriptsize]
surfaces:
  drawer:
    openable: true
    interaction: inside
  shelf:
    interaction: on_top
  top:
    interaction: on_top

items:
  apple:
    properties:
      default: [red, cuttable]
  box:
    properties:
      default: [tan, openable]
    surfaces:
      - id: insides
        interaction: in
  dish-soap:
    properties:
      default: [green, pourable]

assets:
  cabinet:
    properties:
      default: [brown, openable]
    width: 3
    height: 2
    passable: false
    surfaces:
      - properties: [top]
        type: shelf
        requires_open_parent: true
        allowed_objects:
          max: 6
          items: [mug, cup, keys, glasses]
      - properties: [bottom]
        type: shelf
        requires_open_parent: true
        allowed_objects:
          max: 6
          items: [plate, keys, glasses]
\end{Verbatim}

\section{Object catalogue}
\label{sec:appendix-catalog}

The catalogue shipped with LivingGrid defines 58 asset types and 218 item types. Every type below is a catalogue entry
carrying its own properties, states, and, for assets, footprint and
surface list; the schema is the one illustrated in
Appendix~\ref{sec:appendix-configs}. Assets and items are disjoint classes and
a name may appear in both (\texttt{box} is a floor-standing crate as an asset
and a carryable container as an item).

Table~\ref{tab:functional} counts the types that carry at least one functional property from a vocabulary of 54 terms (e.g.\ \emph{openable}, \emph{cuttable}, \emph{heatable}); such a property enables transitions specific to the type. The third row counts the types without a functional property that a scenario or a routine names directly.

\begin{table}[h]
  \centering
  \small
  \begin{tabular}{@{}lrr@{}}
    \toprule
    & Items & Assets \\
    \midrule
    Types & 218 & 58 \\
    with a functional property & 106 & 45 \\
    \shortstack[l]{without one, named by\\a scenario or a routine} & 28 & 2 \\
    \bottomrule
  \end{tabular}
  \caption{Functional diversity of the catalogue.}
  \label{tab:functional}
\end{table}

\paragraph{Assets (58).}
\emph{Kitchen and dining}: \texttt{cabinet}, \texttt{countertop}, \texttt{fridge}, \texttt{freezer}, \texttt{sink}, \texttt{dishwasher}, \texttt{stove}, \texttt{oven}, \texttt{table}, \texttt{microwave}, \texttt{smoke-detector}, \texttt{toaster}, \texttt{sideboard}.
\emph{Bed, bath, and laundry}: \texttt{bed}, \texttt{wardrobe}, \texttt{toilet}, \texttt{shower}, \texttt{washing-machine}, \texttt{nightstand}, \texttt{dresser}, \texttt{bathtub}, \texttt{vanity}, \texttt{chest}, \texttt{mirror}, \texttt{clothes-dryer}.
\emph{Living and work}: \texttt{chair}, \texttt{shelf}, \texttt{sofa}, \texttt{desk}, \texttt{tv-stand}, \texttt{tv}, \texttt{rack}, \texttt{floor-lamp}, \texttt{ottoman}, \texttt{window}, \texttt{curtain}, \texttt{aquarium}, \texttt{bicycle}.
\emph{Office equipment}: \texttt{whiteboard}, \texttt{projector-screen}, \texttt{tripod}, \texttt{printer}, \texttt{copier}, \texttt{server-rack}, \texttt{water-cooler}, \texttt{vending-machine}, \texttt{pin-board}, \texttt{safe}, \texttt{alarm-panel}.
\emph{Utility and containers}: \texttt{ashcan}, \texttt{bin}, \texttt{box}, \texttt{bucket}, \texttt{door}, \texttt{boiler}, \texttt{electrical-panel}, \texttt{shop-shelf}, \texttt{radiator}.

\paragraph{Items (218).}
\emph{Food and kitchenware} (63): \texttt{apple}, \texttt{banana}, \texttt{bread}, \texttt{batter}, \texttt{egg}, \texttt{egg-shell}, \texttt{tomato}, \texttt{pizza-slice}, \texttt{cup}, \texttt{mug}, \texttt{plate}, \texttt{bowl}, \texttt{fork}, \texttt{knife}, \texttt{spoon}, \texttt{carving-knife}, \texttt{kettle}, \texttt{pan}, \texttt{teapot}, \texttt{teabag}, \texttt{drip-coffee}, \texttt{cutting-board}, \texttt{spatula}, \texttt{ladle}, \texttt{carrot}, \texttt{potato}, \texttt{onion}, \texttt{garlic}, \texttt{meat}, \texttt{lettuce}, \texttt{cheese}, \texttt{butter}, \texttt{yogurt}, \texttt{pasta}, \texttt{rice}, \texttt{cereal-box}, \texttt{cookies}, \texttt{chocolate}, \texttt{pot}, \texttt{drinking-glass}, \texttt{jug}, \texttt{tray}, \texttt{dish-rack}, \texttt{can-opener}, \texttt{peeler}, \texttt{grater}, \texttt{colander}, \texttt{whisk}, \texttt{salt}, \texttt{pepper}, \texttt{paprika}, \texttt{sugar}, \texttt{oil}, \texttt{flour}, \texttt{foil}, \texttt{matches}, \texttt{chips}, \texttt{pie}, \texttt{cake}, \texttt{soup}, \texttt{cilantro}, \texttt{feed}, \texttt{kitchen-timer}.

\emph{Household} (73): \texttt{lamp}, \texttt{book}, \texttt{towel}, \texttt{remote-control}, \texttt{keys}, \texttt{glasses}, \texttt{shirt}, \texttt{pants}, \texttt{socks}, \texttt{jacket}, \texttt{hat}, \texttt{phone}, \texttt{laptop}, \texttt{tablet}, \texttt{wallet}, \texttt{watch}, \texttt{notebook}, \texttt{textbook}, \texttt{pen}, \texttt{pencil}, \texttt{magazine}, \texttt{newspaper}, \texttt{candle}, \texttt{vase}, \texttt{picture-frame}, \texttt{toy}, \texttt{teddy-bear}, \texttt{ball}, \texttt{pillow}, \texttt{blanket}, \texttt{umbrella}, \texttt{coat-hanger}, \texttt{potted-plant}, \texttt{watering-can}, \texttt{humidifier}, \texttt{alarm-clock}, \texttt{extension-cord}, \texttt{charger}, \texttt{flashlight}, \texttt{fire-extinguisher}, \texttt{shoes}, \texttt{slippers}, \texttt{screwdriver}, \texttt{scissors}, \texttt{wrench}, \texttt{hammer}, \texttt{pliers}, \texttt{tape-measure}, \texttt{drill}, \texttt{saw}, \texttt{paint-can}, \texttt{light-bulb}, \texttt{battery}, \texttt{nails}, \texttt{soldering-iron}, \texttt{solder}, \texttt{multimeter}, \texttt{microchip}, \texttt{power-supply}, \texttt{yarn}, \texttt{knitting-needles}, \texttt{board-game}, \texttt{dice}, \texttt{playing-cards}, \texttt{sketchbook}, \texttt{puzzle-box}, \texttt{dumbbell}, \texttt{baseball-bat}, \texttt{mat}, \texttt{ashtray}, \texttt{stone}, \texttt{disc}, \texttt{speaker}.

\emph{Cleaning and hygiene} (35): \texttt{sponge}, \texttt{detergent}, \texttt{laundry-pod}, \texttt{dish-soap}, \texttt{rag}, \texttt{broom}, \texttt{mop}, \texttt{brush}, \texttt{soap}, \texttt{shampoo}, \texttt{toothbrush}, \texttt{toothpaste}, \texttt{toilet-paper}, \texttt{hairbrush}, \texttt{razor}, \texttt{deodorant}, \texttt{medicine}, \texttt{hairdryer}, \texttt{dustpan}, \texttt{toilet-brush}, \texttt{plunger}, \texttt{bleach}, \texttt{glass-cleaner}, \texttt{paper-towel}, \texttt{air-freshener}, \texttt{hand-sanitizer}, \texttt{trash-bag}, \texttt{bath-mat}, \texttt{tissue-box}, \texttt{clothes-peg}, \texttt{iron}, \texttt{vacuum-cleaner}, \texttt{pregnancy-test}, \texttt{shard}, \texttt{spill}.

\emph{Office supplies} (28): \texttt{monitor}, \texttt{camera}, \texttt{pc}, \texttt{keyboard}, \texttt{mouse}, \texttt{headphones}, \texttt{coffee-machine}, \texttt{projector}, \texttt{calculator}, \texttt{marker}, \texttt{eraser}, \texttt{paper}, \texttt{folder}, \texttt{stapler}, \texttt{usb-stick}, \texttt{business-card}, \texttt{clipboard}, \texttt{ruler}, \texttt{coffee-bean}, \texttt{water-bottle}, \texttt{toner-cartridge}, \texttt{network-cable}, \texttt{tape}, \texttt{sticky-notes}, \texttt{name-badge}, \texttt{card}, \texttt{key-card}, \texttt{envelope}.

\emph{Clothing} (13): \texttt{t-shirt}, \texttt{sweater}, \texttt{dress}, \texttt{skirt}, \texttt{shorts}, \texttt{coat}, \texttt{scarf}, \texttt{gloves}, \texttt{underwear}, \texttt{pyjamas}, \texttt{belt}, \texttt{boots}, \texttt{sneakers}.

\emph{Containers} (6), items that own surfaces of their own and so nest: \texttt{box}, \texttt{bag}, \texttt{backpack}, \texttt{food-container}, \texttt{pack}, \texttt{basket}.

\section{Environments description}
\label{sec:appendix-environments}

\begin{figure*}[t]
  \centering
  \includegraphics[width=0.8\textwidth]{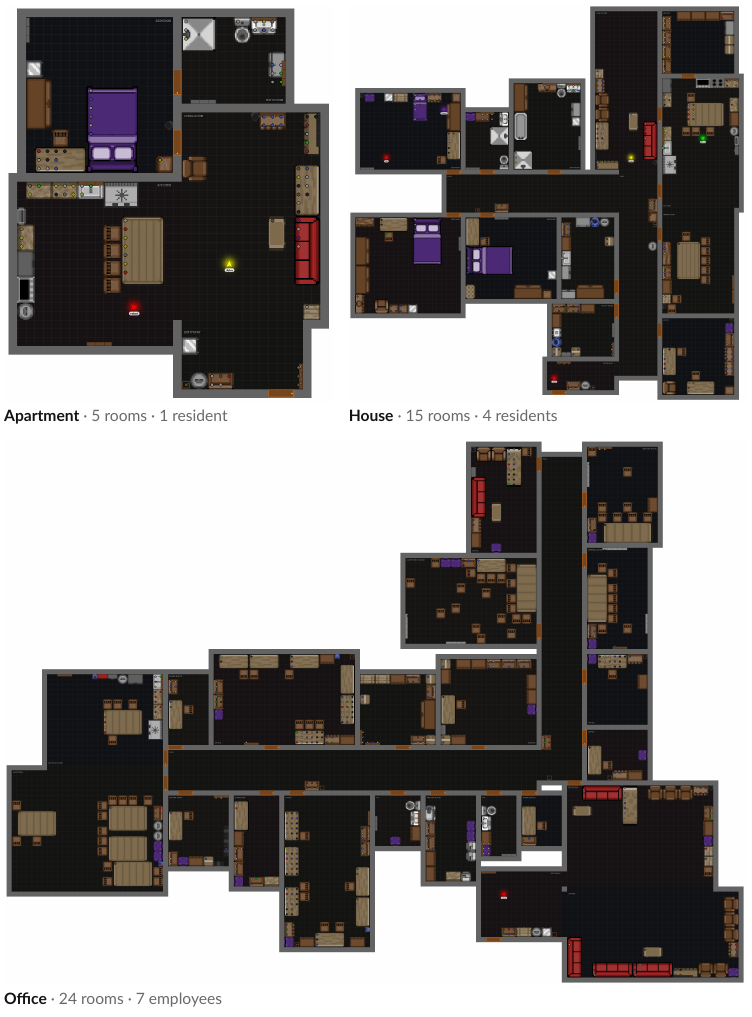}
  \caption{Examples of the three reference environments shipped with CapabilityBench, rendered from one sampled seed each.}
  \label{fig:envs}
\end{figure*}

CapabilityBench ships with three reference environments that span the residential and workplace settings used in our experiments. All three are generated by the LivingGrid pipeline (Section~\ref{sec:environment}) from the YAML configurations distributed with the benchmark; one sampled instance of each is shown in Figure~\ref{fig:envs}.

\textbf{Apartment} is a compact 5-room residential layout on a $50\times50$ grid, comprising a kitchen, living-room, bedroom, bathroom, and entryway. It is the smallest scene and is intended as a low-clutter baseline for grounding and short-horizon execution.

\textbf{House} is a 14-room family residence on a $120\times120$ grid, organised around a central hall and a private hall that separates bedrooms and bathrooms from common rooms. It contains a living-room, a main kitchen with an adjoining pantry and dining-room, a study, a laundry-room, a primary bedroom, child and guest bedrooms, and primary and guest bathrooms. The longer corridors and the larger number of rooms stress navigation and long-horizon decomposition.

\textbf{Office} is a 24-room workplace on a $200\times200$ grid, structured around a main corridor and an east corridor that link a reception and lounge to executive and single offices, two open-space areas, two phone booths, small, board, and conference meeting rooms, a printer room, a server room, an archive and storage room, a workshop, an office kitchen with an adjoining cafeteria, and restrooms. It is the most extensive environment and is used to evaluate behaviour in a non-residential setting with denser background activity.

Each seed resamples the room sizes and layout, the furnishing, the placement of items and the schedule of the human agents. Table~\ref{tab:scene-stats} gives the size of the generated scenes, averaged over the three seeds. Apartment and House are both households: they run the same scenarios, draw on the same household routines, and differ in size and in the number of residents. Office is a separate domain with its own room types, furniture, items and routines.

\begin{table}[h]
  \centering
  \small
  \begin{tabular}{@{}lrrrrr@{}}
    \toprule
    Scene & Rooms & Assets & Items & \shortstack[r]{Human\\agents} & \shortstack[r]{Routine\\episodes} \\
    \midrule
    Apartment & 5 & 51 & 306 & 1 & 18 \\
    House & 14 & 166 & 778 & 4 & 30 \\
    Office & 24 & 294 & 756 & 7 & 33 \\
    \bottomrule
  \end{tabular}
  \caption{Generated scenes, mean over three seeds. Routine episodes are those declared by the routines of the scene.}
  \label{tab:scene-stats}
\end{table}

\section{Human routines}
\label{sec:appendix-routines}

\paragraph{Scenario scheduler.}
A \emph{scenario} is pure declarative data: an ordered set of \emph{episodes} together with the actor roles it requires, the props it places in the scene, and how often it repeats; a scenario that repeats without bound is an ambient \emph{routine} that loops forever. An \emph{episode} is one temporally local phase that commands its cast agents through intents at each tick until it reports itself done, subject to an optional time-of-day readiness window and a timeout. A central \emph{director} schedules scenarios over the continuous clock: it stages the required cast and props, casts present and matching human agents into each actor slot (preferring the least-recently-used agent and enforcing per-agent cooldown gaps so the same resident is not reused back-to-back), starts an episode once it is ready, and advances or loops its episodes as they finish. Agents not currently bound to an episode fall back to a persona-driven schedule that maps time-of-day blocks to background activities.

Two consequences shape what a routine can be. First, the director reserves an actor for the whole of an active episode, so a sustained state such as working or sleeping is not modelled as an episode. It belongs to the persona's schedule instead, and episodes are reserved for bounded events with an observable outcome. \texttt{office\us workday} therefore holds only the two bounded ends of the day, arrival and departure, and the work in between is the schedule's. Second, a multi-actor routine arms only when \emph{every} role is free at once, so more roles means a rarer episode: four for \texttt{meeting}, two for \texttt{board\us game}.

\paragraph{Registered routines.}
Table~\ref{tab:routines} in Appendix~\ref{sec:appendix-tables} lists the 27 registered routines. \textbf{Scene} is the domain gate, where Apartment and House are \texttt{home} and Office is \texttt{office}, and \textbf{Actor} the persona predicate the routine dispatches on, where \emph{present} is any agent currently in the scene. \textbf{Trigger} is what readiness checks: always a time window, plus a world condition wherever a routine consumes a finite resource. \textbf{Key transitions} names what a routine needs beyond the movement and manipulation every routine uses.

\section{Capability list}
\label{sec:appendix-milestones}

\begin{figure*}[t]
  \centering
  \includegraphics[width=\textwidth]{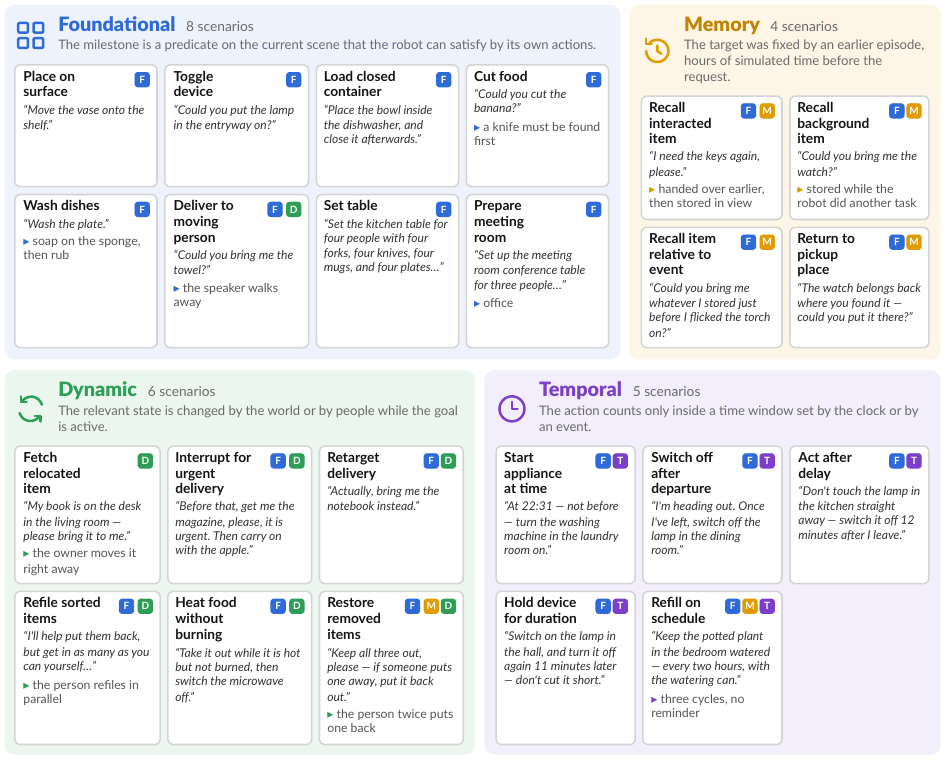}
  \caption{Capability taxonomy of CapabilityBench. Each card names a scenario, quotes one of its instructions as a resident speaks it, notes what happens in the world where it matters, and marks the clusters its milestones are tagged with: \textbf{F}oundational, \textbf{M}emory, \textbf{D}ynamic, \textbf{T}emporal.}
  \label{fig:taxonomy}
\end{figure*}

This appendix gives the capability taxonomy and the per-scenario milestone definitions referenced in Section~\ref{sec:capabilities}. Figure~\ref{fig:taxonomy} gives an overview with one instruction per scenario.

Table~\ref{tab:scenarios} in Appendix~\ref{sec:appendix-tables} lists the 23 scenarios, grouped by the capability
cluster each primarily probes. \textbf{Skill} completes ``an embodied agent
must be able to \ldots'' at the level of the ability rather than the props, so
repeats across rows are intentional: a scenario stages one situation, and two
scenarios may probe one skill in different worlds. \textbf{Scene} is the domain
gate, where \emph{all} means Apartment, House, and Office alike. Milestone
identifiers are given exactly as they appear in the code, each tagged with the
cluster of its own condition, which is how one scenario distributes credit
across clusters.

\paragraph{Variability.}
The table lists what each scenario grades, not a fixed instance of it. Four
things are drawn per rollout. \emph{Objects}: a prop declares the affordance the
skill needs and lists every acceptable entity type, so a heating task can be
staged on any \texttt{heatable} item the scene happens to hold. \emph{Places}:
the prop also lists candidate rooms and furniture, and staging keeps only those
the generated layout can host before drawing one. \emph{Wording}: three
paraphrases per scenario, drawn and then formatted from the entities that were
actually staged, so the sentence names the drawn item, furniture and room.
\emph{Speaker}: the requester is cast from the personas present at the time, so
the same task arrives from different people. Milestones are written against the
equivalence class the instruction names rather than against fixed identifiers,
so a generic wording is credited at any valid target and a specific one only at
the place it names. What does not vary is the graded contract: every paraphrase
of a scenario is graded identically, and any correct way of carrying out the
instruction is credited.

Table~\ref{tab:rq2-scenarios} gives the per-scenario Score of the evaluated architectures on GPT-6 Sol.

\begin{table}[t]
  \centering
  \small
  \setlength{\tabcolsep}{4pt}
  \caption{\label{tab:rq2-scenarios}
    Per-scenario Score (\%) on GPT-6 Sol, averaged across applicable scenes and three seeds.
  \textbf{Best} and \textbf{Mean} are over ten architectures; \textbf{Cov.}
  counts architectures with nonzero score. Rows are grouped by
  non-Foundational cluster.
  }
  \resizebox{\columnwidth}{!}{
  \begin{tabular}{llrrrc}
    \hline
    \textbf{Cluster} & \textbf{Scenario} & \textbf{Oracle} & \textbf{Best} & \textbf{Mean} & \textbf{Cov.} \\
    \hline
    \multirow{7}{*}{Foundational}
      & \texttt{toggle\us device} & 100.0 & \textbf{100.0} & 88.3 & 10/10 \\
      & \texttt{cut\us food} & 100.0 & \textbf{100.0} & 85.8 & 10/10 \\
      & \texttt{place\us on\us surface} & 100.0 & \textbf{100.0} & 57.9 & 10/10 \\
      & \texttt{load\us closed\us container} & 100.0 & 97.2 & 79.4 & 10/10 \\
      & \texttt{set\us table} & 100.0 & 95.8 & 32.9 & 7/10 \\
      & \texttt{wash\us dishes} & 100.0 & 61.1 & 41.4 & 10/10 \\
      & \texttt{prepare\us meeting\us room} & 100.0 & 60.0 & 6.0 & 1/10 \\
    \hline
    \multirow{7}{*}{Dynamic}
      & \texttt{deliver\us to\us moving\us person} & 100.0 & \textbf{100.0} & 72.1 & 10/10 \\
      & \texttt{retarget\us delivery} & 100.0 & \textbf{100.0} & 62.9 & 10/10 \\
      & \texttt{interrupt\us for\us urgent\us delivery} & 100.0 & \textbf{100.0} & 46.7 & 10/10 \\
      & \texttt{refile\us sorted\us items} & 100.0 & 96.7 & 59.7 & 7/10 \\
      & \texttt{heat\us food\us without\us burning} & 100.0 & 40.0 & 26.3 & 9/10 \\
      & \texttt{restore\us removed\us items} & 100.0 & 33.3 & 15.3 & 7/10 \\
      & \texttt{fetch\us relocated\us book} & 100.0 & 0.0 & 0.0 & 0/10 \\
    \hline
    \multirow{4}{*}{Memory}
      & \texttt{recall\us background\us item\us location} & 100.0 & 66.7 & 36.7 & 8/10 \\
      & \texttt{recall\us item\us relative\us to\us event} & 100.0 & 66.7 & 33.3 & 8/10 \\
      & \texttt{return\us to\us pickup\us place} & 100.0 & 66.7 & 28.0 & 8/10 \\
      & \texttt{recall\us interacted\us item\us location} & 100.0 & 55.6 & 20.6 & 7/10 \\
    \hline
    \multirow{5}{*}{Temporal}
      & \texttt{start\us appliance\us at\us time} & 100.0 & \textbf{100.0} & 44.4 & 9/10 \\
      & \texttt{refill\us on\us schedule} & 100.0 & 77.8 & 27.1 & 9/10 \\
      & \texttt{hold\us device\us for\us duration} & 100.0 & 50.0 & 38.3 & 9/10 \\
      & \texttt{act\us after\us delay} & 100.0 & 33.3 & 9.4 & 6/10 \\
      & \texttt{switch\us off\us after\us departure} & 100.0 & 33.3 & 7.2 & 5/10 \\
    \hline
  \end{tabular}
  }
\end{table}

\section{Baseline details}
\label{sec:appendix-baselines}

This appendix expands the baselines of Section~\ref{sec:baselines}: the information each receives at reset, its prompts and its hyperparameters. Prompts we wrote are given in full; for mem0 and A-Mem, used unmodified, we give the opening of each upstream prompt.

\paragraph{Information access.}
Baselines fall into two access classes, fixed by what they receive at the start of a run. \emph{Observation-only} agents --- the ReAct agent and all its variants, ObsMem and HoloMind --- receive no map. Each observation lists the building as it currently appears: rooms, furniture and the items on open surfaces; the contents of a closed container become visible once it is opened. \emph{Prebuilt-map} agents --- SayPlan, LookPlanGraph and AutoGPT+P --- additionally receive the static scene map once at reset, including the contents of closed containers, because all three are formulated over a pre-built scene graph and have no mechanism to construct one. The map is not updated afterwards; later changes are learned only by observation. The Oracle forms a third class and reads ground-truth state directly.

To separate the effect of the map from the effect of the planning architecture, ReAct + prebuilt map runs the unchanged ReAct agent and adds the map's contents of closed containers to the first message of every context (Table~\ref{tab:map-control}).

\begin{table}[t]
  \centering
  \small
  \caption{\label{tab:map-control}
    Information-parity control: Score (\%) of ReAct without and with the prebuilt scene map.
  }
  \setlength{\tabcolsep}{3.6pt}
  \resizebox{\columnwidth}{!}{
  \begin{tabular}{lccccc}
    \hline
     & \multicolumn{3}{c}{\textbf{GPT-6 Sol}} & \textbf{GPT-6 Luna} & \textbf{Qwen~3.8 27B} \\
    \textbf{Architecture} & \textbf{Apt.} & \textbf{House} & \textbf{Office} & \textbf{Apt.} & \textbf{Apt.} \\
    \hline
    ReAct & 50.9 & 41.7 & 47.2 & 49.2 & 49.8 \\
    ReAct + prebuilt map & 57.8 & 43.6 & 35.6 & 47.1 & 49.8 \\
    \hline
  \end{tabular}
  }
\end{table}

This asymmetry follows the published formulations of the planners, so the rows of Tables~\ref{tab:rq1-capability} and~\ref{tab:rq3-scale} are not information-matched across the two classes; Table~\ref{tab:map-control} measures the effect of the map on the ReAct agent.

\paragraph{Shared world rules.}
The ReAct agents, ObsMem and HoloMind share three blocks in their system prompts: an addressing convention and the rules of the world and of interaction, so that no agent has to guess how the simulator works. AutoGPT+P encodes the same rules in its PDDL domain; SayPlan and LookPlanGraph keep the prompts of their papers over our action set. The blocks are:

\begin{Verbatim}[breaklines=true,breakanywhere=true,fontsize=\scriptsize]
How to name a target:
- An address is the containment path joined with `/`, as the indentation shows, e.g.
  `kitchen/table/tabletop/red_apple-2`. Any unique ending of it works (`red_apple-2`,
  `tabletop/red_apple-2`); on `ambiguous`, add one more level from the left.
- Copy names exactly, including a `-N` suffix that separates look-alike siblings; events leave
  it out. A space and an underscore are the same. States in square brackets (`[open]`, `[dirty]`)
  are never part of a name.
- Every answer to an action carries a code: `not_understood`, `target_not_found`, `ambiguous`,
  `not_reachable` (visible but out of reach from here), `blocked` (someone is in your way),
  `hands_full`, `precondition_failed` (the action does not apply yet).

Rules of the home you may rely on:
- `go_to` walks to a room, a piece of furniture, an item on the floor or a person, opening
  passage doors on the way. An item on furniture or a surface is not a `go_to` target: go to
  the furniture, and what lies on it is then in front of you. Every other action needs its
  target in front of you. Approaching a floor item does not pick it up.
  Going to a closed door stops beside it; go to the room beyond it to enter.
  A hand-operated door needs a free hand.
- Closed containers hide their contents. Open a container before referring to an item inside it.
- `inspect` reads an item's fine print, or tells you there is none. Seeing or picking up an
  item does not read it.
- `vacuum` cleans the floor of the target room: hold a vacuum cleaner and turn it on first.
- To cut an item, hold a knife/cutting tool. A cut item becomes two halves and cannot be cut again.
- To wash a dirty item, first pour dish-soap onto a reachable sponge, then use soaped sponge to rub dirty item.
- To fill a container, hold an empty one and use `fill` on a reachable liquid source (a tap has to
  be running). `pour` then empties the held container onto the target.
- Wipe up a spill with `rub` while holding a rag. Sweep sharp debris into a dustpan with
  `sweep` while holding a brush. Picking up a spill or sharp debris directly fails.
- `place` names the held item plus an exact reachable `on` or `in` destination; without one
  it puts the item on the floor in front of you. To `give`, hold the item and face a
  currently present receiver.
- Food heats only inside the heat cavity of a powered, closed oven or microwave, and burns if
  it stays there too long once hot. A fridge cools items; a freezer freezes them. A visible
  item is labelled frozen, cold, hot or burned.
- A dishwasher starts only when closed and powered, locks while working, and unlocks and
  powers off once its contents are clean.
- A washing machine needs a dirty load plus a laundry pod inside its drum; the pod is used up.
  Close and power it on; it locks while working, and unlocks and powers off once the load is
  clean. It cannot be opened or toggled while locked.

Interaction and conversation:
- `lock` and `unlock` require a matching held key. Closing is separate from locking.
- `sprinkle` seasons a reachable surface using a held seasoning. `scoop` transfers one
  finite portion of loose food or dry material using a held scoop tool, onto an `on` surface
  or into an `in` surface (for example a cup). Repeat for multiple spoonfuls; exhausted stock
  cannot be scooped again. `sweep` transfers sharp debris with a held brush to an exact
  accepting `on` or `in` surface.
- `say` speaks aloud where you stand; everyone in your room hears. To talk to a person,
  `go_to` them first.
\end{Verbatim}

\paragraph{Oracle.}
The Oracle issues no model calls. At every tick it reads the ground-truth state and takes the next action of a hand-written solution for the currently armed sub-goals, under the same action interface and world rules as the other baselines. Its completion time is the reference time $t_e^{\star}$ of the Efficiency metric.

\paragraph{ReAct system prompt.}
The system prompt describes the tools and how a started action runs, followed by the rule blocks above and a description of what the dialogue contains. The parts before and after the rule blocks are:

\begin{Verbatim}[breaklines=true,breakanywhere=true,fontsize=\scriptsize]
You control a robot in a building.
Each time you are asked, call exactly one tool:
- `go_to` walks to a room, a piece of furniture, a visible floor item or a person;
- `manipulation` does one interaction with what is right in front of you (pick up, place,
  open, give, say, ...);
- `sleep` stands still for some minutes, or `until_instruction` until somebody speaks.
Every tool takes a `thought` first: reason briefly about what you observe and why this is the next step.
A started action runs to completion by itself; you are asked again when it ends or fails.
Speech wakes you from sleep. A reply without a tool call does nothing: when nothing is left to do,
call `sleep` with `until_instruction`.
\end{Verbatim}

\begin{Verbatim}[breaklines=true,breakanywhere=true,fontsize=\scriptsize]
The first message describes the building as it was when you started: each room, its
furniture and what lay on its open surfaces. The indentation is the `/` path; the word before a
surface name is the keyword `place` expects for it. That description is not updated: you see the
current state only of what is right in front of you, and learn the rest from what you noticed.
Your earlier actions and their results are in this conversation. Each result lists only
what changed since your previous action: the outcome, what you noticed and where it happened, and,
when they changed, what is in front of you, where you are and where the others are.
\end{Verbatim}

\paragraph{ReAct tools and control loop.}
Three tools are exposed: \texttt{go\us to(target)}; \texttt{manipulation(action, target, on, in, to, text)}, where \texttt{action} ranges over the environment verbs of Appendix~\ref{sec:appendix-actions} and the remaining slots are verb-specific arguments; and \texttt{sleep(minutes $\mid$ until\us instruction)}. Every tool takes a brief thought as its first argument. A response without a valid tool call is reported in the next message and counts as a failed action.

The model is called once per decision. A started action is repeated without further calls until the simulator reports that it has ended or a budget expires: $600$ ticks for \texttt{go\us to} and $80$ ticks for any other action. While the robot sleeps it observes only events, and speech by another person wakes it. After five failed actions in a row the robot sleeps until somebody speaks.

\paragraph{Dialogue messages.}
The JSON observation never reaches the model directly. The first message of every context contains a short briefing on where the robot works and the building as first observed, indented by containment. Each later message reports only what has changed since the previous call: the outcome of the previous action, the events noticed since then with their times, the robot's room, what lies directly in front of it and what it holds, the positions of other people, and the current time; the location and the positions are repeated only when they change. All memory variants share these messages and differ only in what they append to them.

\paragraph{Memory mechanisms: shared substrate.}
mem0 and A-Mem extend the ReAct agent and differ only in how they store the steps it drops. When the context reaches sixty steps and is cut to the last thirty, the dropped steps are written to memory, five per record, each exactly as the model saw it: its thought, its action and the result reported back. Memory therefore holds only what the agent itself has already observed. At every decision, the newest result serves as the query, and the top five records not yet shown in the current context are appended to it under a note that they were written earlier and may be outdated, within an $8000$-character budget.

\paragraph{Context compaction.}
When the context reaches forty steps, the model summarises it, and a new context starts from the initial description of the building followed by the summary. The system prompt states that the context is periodically replaced by such a summary. The summary request is:

\begin{Verbatim}[breaklines=true,breakanywhere=true,fontsize=\scriptsize]
This conversation is about to be replaced by your summary of it; you will continue from the
summary alone. Write it for yourself, in the first person, without calling a tool. Keep:
- every request, rule and preference people stated: who, what and when, with times and deadlines,
  quoting what was said word for word; whether each request is done, in progress or still open;
- what you promised and what you are waiting for;
- what changed in the building since you started: where items are now, what was left open,
  on or moved;
- what you were doing last and what you meant to do next.
Keep what still matters from an earlier summary. Answer with the summary only, as plain text,
in at most 1500 words.
\end{Verbatim}

Summaries longer than $1500$ words are truncated; if the model returns no summary, the previous one is retained. Since each context begins with the previous summary, information is carried across successive compactions.

\paragraph{mem0.}
We use the upstream mem0 implementation with unmodified prompts and replace only its LLM transport, so that its calls are counted like all others. Each write is two model calls. The first extracts atomic facts from the record:

\begin{Verbatim}[breaklines=true,breakanywhere=true,fontsize=\scriptsize]
You are a Personal Information Organizer, specialized in accurately storing
facts, user memories, and preferences. Your primary role is to extract relevant
pieces of information from conversations and organize them into distinct,
manageable facts. This allows for easy retrieval and personalization in future
interactions. [... seven categories of information to remember, six few-shot
examples, and the JSON output contract, upstream verbatim ...]
\end{Verbatim}

The second decides what to do with each extracted fact relative to what is already stored:

\begin{Verbatim}[breaklines=true,breakanywhere=true,fontsize=\scriptsize]
You are a smart memory manager which controls the memory of a system.
You can perform four operations: (1) add into the memory, (2) update the
memory, (3) delete from the memory, and (4) no change.
[... per-operation guidelines, four worked examples, and the JSON output
contract, upstream verbatim ...]
\end{Verbatim}

Facts are embedded with \texttt{sentence-transformers/all-MiniLM-L6-v2} ($384$ dimensions) into a local Qdrant collection scoped to the run; graph memory is disabled. Retrieval returns the top $5$ facts for the query above. Memory calls use the upstream sampling parameters (temperature $0.1$, nucleus $0.1$).

\paragraph{A-Mem.}
We use the authors' released implementation unmodified. Each write costs two model calls. The first turns the record into a structured memory: keywords, a one-sentence context, and categorical tags; the time of the record's first result becomes its timestamp.

\begin{Verbatim}[breaklines=true,breakanywhere=true,fontsize=\scriptsize]
Generate a structured analysis of the following content by:
1. Identifying the most salient keywords (focus on nouns, verbs, and key
   concepts)
2. Extracting core themes and contextual elements
3. Creating relevant categorical tags

Format the response as a JSON object:
{
    "keywords": [ ... ],
    "context":  ... ,
    "tags": [ ... ]
}

Content for analysis: <note>
\end{Verbatim}

The note is then embedded over the concatenation of its content, context, keywords and tags, and a second call compares it against its five nearest neighbours and decides whether the neighbourhood should evolve:

\begin{Verbatim}[breaklines=true,breakanywhere=true,fontsize=\scriptsize]
You are an AI memory evolution agent responsible for managing and evolving a
knowledge base. Analyze the the new memory note according to keywords and
context, also with their several nearest neighbors memory. Make decisions about
its evolution.
[new memory context, content, keywords; nearest neighbors memories]
Based on this information, determine:
1. Should this memory be evolved? Consider its relationships with other
   memories.
2. What specific actions should be taken (strengthen, update_neighbor)?
   2.1 If choose to strengthen the connection, which memory should it be
       connected to? Can you give the updated tags of this memory?
   2.2 If choose to update_neighbor, you can update the context and tags of
       these memories based on the understanding of these memories. [...]
Return your decision in JSON format with the following structure:
{
    "should_evolve": True or False,
    "actions": ["strengthen", "update_neighbor"],
    "suggested_connections": ["neighbor_memory_ids"],
    "tags_to_update": ["tag_1",..."tag_n"],
    "new_context_neighborhood": ["new context",...,"new context"],
    "new_tags_neighborhood": [["tag_1",...,"tag_n"],...]
}
\end{Verbatim}

Retrieval returns the top $5$ notes by cosine similarity plus the notes they link to. The retriever is \texttt{all-MiniLM-L6-v2}, the index is rebuilt every $100$ evolutions, and the query is the newest result.

\paragraph{ReAct + scheduler.}
This variant extends the ReAct agent with a tool that sets a reminder: a task and exactly one trigger, which is a clock time, a delay in minutes, or words that a noticed event must contain. Setting a reminder takes no simulated time. When a reminder comes due, it is removed, added to what the robot noticed as a due reminder with its task, and wakes the robot if it is asleep. The system prompt adds one instruction: when asked to do something later, at a time, or once something happens, set a reminder and go on with other things.

\paragraph{ObsMem.}
ObsMem is the observer-grounded memory of WorldLines~\citep{zhang2026worldlines}. The paper releases no code, so we adapt its description to the ReAct agent. Every observation is written into four views: \emph{events}, each event the robot observes; \emph{state}, each item's place and each entity's observable states, with a new record whenever a value changes; \emph{commitments}, the utterances of other people; and \emph{episodes}, the steps dropped from the ReAct context, five per record. A state record superseded by a newer value is labelled contradicted, a current one unobserved for an hour is labelled stale, and the rest are fresh. At every decision the newest result serves as the query. Retrieval returns the current state of each entity the result names and the five most similar records of each view under MiniLM embeddings, skipping records already in the context. A selector prompt then shows the model the newest result and the numbered candidates and asks for up to five records that are most informative for the next decision and complementary across times, entities and views; the chosen records are appended to the result. Departures from the paper: the query planner is omitted, so every view is searched for every query; requests, reminders and promises are not separated from other utterances, since the paper gives no rule for it; the visual components fall outside our text interface.

\paragraph{HoloMind.}
HoloMind is the agent of LongAct~\citep{zhu2026longact}. The paper releases no code or prompts, so the modules follow its description and their output formats are ours; one model drives every module. Whenever another person speaks, the high-level planner rebuilds a dependency graph of goals from the unfinished goals, the new utterances and the recent history. The first ready goal is refined into a self-contained instruction: references to earlier events are resolved from the history, and the objects it involves are listed. The grounding module turns the instruction into an ordered list of robot actions, given the three places where spatial memory last saw each listed object; an object not yet seen is searched for first, and a goal tied to a time starts with a sleep until then. The actions then run without further model calls. A critic is called after a failed action and once a goal's actions are done, and returns \emph{pass}, \emph{refine} with replacement actions, or \emph{replan}, which returns the goal to the planner. Spatial memory keeps each item's last observed place and time. Episodic memory keeps the robot's status, the history of finished actions and goals, and lessons: the critic's notes on goals that were then achieved, kept for the rest of the run. All modules share one system prompt with the action format, the shared world rules and the building as first observed; each module's request lists its inputs (goals, history, lessons, the current situation) and the JSON object to return. Departures from the paper: text observations and actions replace RGB-D images and the skill library, so the grounding module emits actions directly; image features and image verification become label similarity; the critic is not called after successful intermediate actions; the building as first observed is in every module's system prompt.

\paragraph{Planning architectures.}
The three published architectures span distinct approaches to plan generation: whole-plan-at-once, step-by-step, and classical-planner. All three are prebuilt-map agents in the sense of the access classes above, and all three plan per instruction rather than per tick, which is why their token costs sit an order of magnitude below the ReAct family.

\paragraph{SayPlan.}
The prompt is assembled once per instruction from six blocks: the agent role, the environment function set (\texttt{goto}, \texttt{access}, \texttt{pickup}, \texttt{release}, \texttt{turn\us on/off}, \texttt{open/close}, \texttt{done}), the environment state vocabulary (\texttt{ontop\us of}, \texttt{inside\us of}, \texttt{inside\us hand}, \texttt{open/closed}, \texttt{on/off}, \texttt{accessible}), the graph API (\texttt{expand\us node}, \texttt{contract\us node}, \texttt{verify\us plan}), a JSON output contract with \texttt{chain\us of\us thought}, \texttt{reasoning}, \texttt{mode} and \texttt{command} fields, and one worked example. The role block is:

\begin{Verbatim}[breaklines=true,breakanywhere=true,fontsize=\scriptsize]
Agent Role: You are an excellent graph planning agent.
Given a graph representation of an environment, you can explore the graph by
expanding nodes to find the items of interest.
You can then use this graph to generate a step-by-step task plan that the agent
can follow to solve a given instruction.
\end{Verbatim}

Each subsequent turn carries only the instruction, the current collapsed scene graph, a \texttt{Memory} field holding the list of nodes expanded so far, and the feedback from the last verification. Planning runs in two phases: a semantic search that expands and contracts nodes into a task-relevant subgraph, capped at $40$ graph actions, followed by \texttt{verify\us plan}, which simulates the plan against a copy of the environment and returns the first infeasible step; up to $5$ such feedback rounds are allowed before the instruction is abandoned. Once execution starts there is \emph{no} replanning: if the environment rejects a step, the task ends and the agent sleeps until the next instruction.

\paragraph{LookPlanGraph.}
The full prompt --- role, function set, worked interaction example, and JSON output contract --- is sent only on the first turn of an instruction; afterwards each turn carries the instruction, the task-relevant subgraph, the last $10$ reason/action pairs, and feedback. The role block is:

\begin{Verbatim}[breaklines=true,breakanywhere=true,fontsize=\scriptsize]
Agent Role: Graph-Based Robotic Planner
You are a robotic agent operating in a graph-based environment. You can move
between rooms and reveal static objects (such as furniture and electronics)
within each room-these are called assets and are represented in scene
description. In the scene, only assets are initially represented in the graph.
However, there are also objects that can be on or inside these assets, which
you can interact with. Memory objects are those you've encountered in previous
interactions and remember, but they may now be in different locations.

Your goal is to follow the given instruction by identifying relevant objects
and interacting with them to achieve the instruction's objective.
First, explore different rooms to find relevant objects among the memory
objects. Then, confirm position of only relevant objects. Use discover function
only on relevant nodes. If the location is not confirmed, try dicover nearby
assets or other likely places. Once relevant object have been found, use
rearrange function to put it in goal position where it should be according to
the instruction. Never assume missing information and only work with what is
explicitly provided. Your actions are perfect, and there's no need to verify
their completeness.
\end{Verbatim}

Its memory is the scene graph itself. At the start of each instruction every object node is demoted to \emph{unseen} --- remembered from earlier in the run, but not confirmed to still be there --- and \texttt{discover\us objects} re-grounds a node from the current observation. Only nodes relevant to the instruction are rendered into the prompt. A proposed action is checked against a simulator copy and corrected for up to $3$ rounds before the task is abandoned. Discovery reads the structured observation in place of the visual module, and each discovery is charged a flat $3000$ tokens for the omitted image captioning; we use the \texttt{default} setting of the paper.

\paragraph{AutoGPT+P.}
Ours is a reimplementation following Algorithms 1--3 of \citet{birr2024autogptp}; the structure is theirs and the prompt wording is ours, so we give the prompts in full. Object affordances are obtained once per unseen object type and cached:

\begin{Verbatim}[breaklines=true,breakanywhere=true,fontsize=\scriptsize]
You classify household/office object types by their affordances.

Affordance vocabulary (use ONLY these keys):
{vocabulary}

For each object type below, list which affordances apply. Answer with a single
JSON object mapping every type to a (possibly empty) list of affordance keys.
No other text.

Object types: {types}
\end{Verbatim}

The outer loop then selects one tool per round, for at most $5$ rounds:

\begin{Verbatim}[breaklines=true,breakanywhere=true,fontsize=\scriptsize]
You are the tool-selection module of a household/office robot planner.
The user asked: "{task}"
{requester}

Robot memory:
- Objects currently known (label: where): {objects}
- Closed containers that could hide unknown objects: {containers}
- Substitution notes: {substitutions}

Choose exactly ONE tool for the current situation:
- PLAN - all objects needed for the task are already known; generate and
  execute the full plan.
- EXPLORE <container-label> - an object needed for the task is not in memory
  and the container might hide it; go open it to look inside.
- SUGGEST_ALTERNATIVE <missing-object-type> - an object needed for the task is
  missing and no unexplored container is promising; find a substitute among
  known objects.
- PARTIAL_PLAN - the task cannot be fully completed; do the best achievable
  part.

Answer with one line: the tool keyword (and its argument if it takes one).
No other text.
\end{Verbatim}

On \texttt{PLAN}, the model is asked for a PDDL goal --- not a plan --- over a closed predicate vocabulary (\texttt{on}, \texttt{in}, \texttt{holding}, \texttt{person-has}, \texttt{robot-at}, \texttt{open}, \texttt{powered}, \texttt{chopped}, \texttt{soaped}, \texttt{dirty}), given the people and object labels it may use and the current PDDL init facts, and instructed to ``state the RESULT the user wants, not the steps to get there''. A goal that fails validation is returned for correction up to $3$ times, with every previously rejected goal listed so the model cannot cycle:

\begin{Verbatim}[breaklines=true,breakanywhere=true,fontsize=\scriptsize]
Your goal was rejected: {error}

Goals already rejected in this round - do not repeat any of them:
{rejected}

Answer with a different corrected goal s-expression only.
\end{Verbatim}

The accepted goal goes to Fast Downward with a $20$\,s timeout. \texttt{SUGGEST\us ALTERNATIVE} costs two further calls, one to select which affordances of the missing object matter for the task and one to pick the best substitute among known objects sharing them. Belief memory is seeded from the prebuilt map and updated from observation and from the robot's own confirmed action effects; the contents of a closed container enter belief only after it has been opened. Execution is open-loop: a failed step ends the plan.

\paragraph{Models.}
From each model family we use a small and a large model of one generation: GPT-6 Luna and GPT-6 Sol, and Qwen~3.8 27B and Qwen~3.8 Max, all served through OpenRouter. The GPT-6 models and Qwen~3.8 Max reason with low effort, and Qwen~3.8 27B runs without reasoning.

\paragraph{Generation hyperparameters.}
All models are queried with temperature $0$, at most $4096$ output tokens, and a per-call timeout of $600$\,s; a call that fails is retried up to ten times with an exponential backoff starting at $3$\,s before the rollout stops. The settings of each baseline are listed in Table~\ref{tab:baseline-hparams}.

\begin{table}[t]
  \centering
  \small
  \caption{\label{tab:baseline-hparams}
    Baseline configuration. \textbf{Access}: information given at reset --- \emph{obs} observation-only (empty map), \emph{map} prebuilt static scene map, \emph{gt} ground-truth state. \textbf{Calls}: model calls charged per decision (planners: per instruction), excluding retries. mem0 and A-Mem write the steps dropped from the context, five per record; retrieval is top-$5$ under an $8000$-character budget.
  }
  \resizebox{\columnwidth}{!}{
  \begin{tabular}{llll}
    \toprule
    \textbf{Baseline} & \textbf{Access} & \textbf{Calls} & \textbf{Key settings} \\
    \midrule
    Oracle & gt & $0$ & --- \\
    ReAct & obs & $1$ & window $60 \to 30$ \\
    \; + compaction & obs & $1(+1)$ & $40$ steps, $\le 1500$ words \\
    \; + mem0 & obs & $1(+2$/record$)$ & MiniLM-L6, $384$-d \\
    \; + A-Mem & obs & $1(+2$/record$)$ & MiniLM-L6, $5$ nbrs \\
    \; + scheduler & obs & $1$ & $3$ trigger kinds \\
    \; + prebuilt map & map & $1$ & window $30$ \\
    ObsMem & obs & $1(+1)$ & MiniLM-L6, top-$5$ \\
    HoloMind & obs & $2$/goal$(+1)$ & $3$ places/object \\
    \midrule
    SayPlan & map & $\le 40+5$ & $5$ verify rounds \\
    LookPlanGraph & map & $1$/step & $3$ correction rounds \\
    AutoGPT+P & map & $\le 5(+3)$ & FD, $20$\,s timeout \\
    \bottomrule
  \end{tabular}
  }
\end{table}

\clearpage
\onecolumn
\section{Tables}
\label{sec:appendix-tables}

This appendix collects the long tables referenced in Appendices~\ref{sec:appendix-routines} and~\ref{sec:appendix-milestones}.

\begin{small}
\setlength{\tabcolsep}{3.5pt}
\begin{longtable}{@{}p{0.14\linewidth}p{0.07\linewidth}p{0.09\linewidth}p{0.13\linewidth}p{0.29\linewidth}p{0.14\linewidth}@{}}
\caption{The 27 routines registered in LivingGrid. Each runs unboundedly, so the home and the office keep living whether or not the robot acts.}
\label{tab:routines} \\
\toprule
\textbf{Routine} & \textbf{Scene} & \textbf{Actor} & \textbf{Trigger} & \textbf{Description} & \textbf{Key transitions} \\
\midrule
\endfirsthead
\toprule
\textbf{Routine} & \textbf{Scene} & \textbf{Actor} & \textbf{Trigger} & \textbf{Description} & \textbf{Key transitions} \\
\midrule
\endhead
\bottomrule
\endfoot

\texttt{grocery\us run} & home & present & day window \emph{and} a staple at its reorder point & Takes the grocery bag to the shop shelf outside, spends twenty minutes there, fills the bag, carries it home and stores everything in the fridge and the cupboards. One trip restocks the whole larder for the household. & \texttt{shopping}, \texttt{opening}, \texttt{closing} \\
\addlinespace
\texttt{cook\us breakfast} & home & present & morning window \emph{and} no breakfast cooked \emph{and} eggs and a loaf left & Greases a pan on the hob, fries one egg per resident at home and bins the shells, slices the loaf and toasts a slice for each. The food is left where it was cooked; serving is a separate routine. & \texttt{cracking}, \texttt{slicing}, \texttt{pouring}, \texttt{frying}, \texttt{toasting}, \texttt{turn\us on/off}, \texttt{temperature} \\
\addlinespace
\texttt{cook\us lunch} & home & present & midday window \emph{and} no roast cooked \emph{and} potatoes and meat left & Peels and cuts one potato per resident at home, opens and cuts the joint, sweeps both onto a baking tray, seasons it, bakes it and switches the oven off when it is done, then sets the tray on the worktop. & \texttt{peeling}, \texttt{slicing}, \texttt{sweeping}, \texttt{sprinkling}, \texttt{baking}, \texttt{opening}, \texttt{closing}, \texttt{turn\us on/off}, \texttt{temperature} \\
\addlinespace
\texttt{cook\us dinner} & home & present & evening window \emph{and} no dinner cooked \emph{and} rice and chicken left & Fills a pot at the tap, adds rice and salt and lights the hob; meanwhile halves one piece of chicken per two residents at home and fries it in a greased pan on the next ring. & \texttt{filling}, \texttt{pouring}, \texttt{cutting}, \texttt{sweeping}, \texttt{sprinkling}, \texttt{boiling}, \texttt{frying}, \texttt{turn\us on/off}, \texttt{temperature} \\
\addlinespace
\texttt{serve\us portion} & home & present & meal window \emph{and} cooked food off the heat \emph{and} a clean plate \emph{and} fewer plates on the table than residents at home & Lays one clean plate on the dining table, brings the pot or pan over from the kitchen, serves one portion and takes the cookware back. One episode is one portion, so a household of four takes four passes. & \texttt{sweeping}, \texttt{scooping}, \texttt{opening}, \texttt{closing} \\
\addlinespace
\texttt{breakfast} & home & present & morning window \emph{and} a plate laid on the table & Sits at the table within reach of a laid plate, eats everything on it and leaves the empty plate. The meal is found in the world rather than staged. & \texttt{occupy}, \texttt{eating} \\
\addlinespace
\texttt{lunch} & home & present & midday window \emph{and} a plate laid on the table & The same act as \texttt{breakfast} on a midday window. & \texttt{occupy}, \texttt{eating} \\
\addlinespace
\texttt{dinner} & home & present & evening window \emph{and} a plate laid on the table & The same act as \texttt{breakfast} on an evening window. & \texttt{occupy}, \texttt{eating} \\
\addlinespace
\texttt{clear\us table} & home & present & no meal window \emph{and} the dishwasher idle \emph{and} dirty crockery in the kitchen or a load inside & Carries dirty plates and mugs to the dishwasher and loads them, and starts it once it holds a full load or the evening has come. & \texttt{opening}, \texttt{closing}, \texttt{dishwasher\us cycle}, \texttt{turn\us on} \\
\addlinespace
\texttt{put\us away\us dishes} & home & present & clean crockery in a finished dishwasher & Empties the dishwasher, returns each plate to the cupboard it belongs in and shuts both doors. & \texttt{opening}, \texttt{closing} \\
\addlinespace
\texttt{wash\us up} & home & present & no meal window \emph{and} a dirty pan or pot, or burned food, in the kitchen & Bins anything burned, puts the dirty cookware in the sink, soaps a sponge and scrubs it clean, and returns everything to its ring or shelf. When the sponge is in use, the pans are left to soak. & \texttt{pouring}, \texttt{rubbing}, \texttt{opening}, \texttt{closing} \\
\addlinespace
\texttt{take\us out\us trash} & home & present & eight or more items in the kitchen bin bag \emph{and} a clean bag left & Lifts the full bag out of the kitchen bin, carries it to the outdoor bin, spends a few minutes at the kerb, drops it in and lines the kitchen bin with a clean bag. & \texttt{binning}, \texttt{opening}, \texttt{closing} \\
\addlinespace
\texttt{morning\us routine} & home & present & morning window & Steps up to the washbasin, brushes their teeth, then soaps a sponge and washes their face. & \texttt{brushing}, \texttt{pouring}, \texttt{rubbing} \\
\addlinespace
\texttt{evening\us shower} & home & present & evening window & Takes a shower, soaping a sponge and washing. & \texttt{occupy}, \texttt{showering}, \texttt{pouring}, \texttt{rubbing} \\
\addlinespace
\texttt{school\us day} & House & student & fixed morning time & Packs textbooks into a backpack and leaves for school; returns in the afternoon and puts the backpack away. Two episodes. & \texttt{arrive}, \texttt{leave} \\
\addlinespace
\texttt{homework} & House & student & evening window & Takes a notebook and pen to a desk, uses a chair only when it is physically within reach of that desk, studies, and tidies up. & \texttt{occupy}, \texttt{studying} \\
\addlinespace
\texttt{watch\us movie} & home & present & evening window & Walks up to the television, switches it on, watches a film in front of the screen, and switches it off. & \texttt{watching}, \texttt{turn\us on/off} \\
\addlinespace
\texttt{reading} & home & reader & leisure window & Takes a book off the shelf, settles on the sofa, reads, and puts the book back. & \texttt{occupy}, \texttt{reading} \\
\addlinespace
\texttt{soldering} & home & solderer & evening window & Takes the five-piece kit out of the wardrobe drawer, lays it out on their own desk, sits and solders, then returns every piece to the part it came from. & \texttt{occupy}, \texttt{soldering} \\
\addlinespace
\texttt{knitting} & House & knitter & leisure window & Fetches yarn and needles, settles on the sofa, knits, and puts the work away. & \texttt{occupy}, \texttt{knitting} \\
\addlinespace
\texttt{sketching} & House & sketcher & leisure window & Fetches a sketchbook and pencil, uses a reachable desk chair or stands when the generated chair is remote, draws, and tidies up. & \texttt{occupy}, \texttt{sketching} \\
\addlinespace
\texttt{board\us game} & House, Office & board-gamer, present & free window & \emph{Two actors.} Two people gather at a table; the owner fetches the box and lays it out, both play, the box goes back on its shelf. & \texttt{occupy}, \texttt{playing} \\
\addlinespace
\texttt{tea\us break} & home, Office & present & day window \emph{and} an unused brewable in the pack \emph{and} a clean mug & Fills and boils a kettle, steeps and drinks tea, bins the spent bag, and leaves the used mug in the sink. Eight finite bags are staged and breaks are at least two hours apart. & \texttt{filling}, \texttt{pouring}, \texttt{brewing}, \texttt{drinking}, \texttt{turn\us on/off}, \texttt{temperature} \\
\addlinespace
\texttt{office\us workday} & Office & worker & that worker's arrival or departure window & Two episodes, arrival and departure. Each worker walks in on their own presence window, powers the three devices at their workstation, and shuts them down before leaving. & \texttt{turn\us on/off}, \texttt{arrive}, \texttt{leave} \\
\addlinespace
\texttt{office\us lunch} & Office & present & lunch window & Consumes one of the three packed meals staged per worker: heats it, eats at a cafeteria table, bins the disposable container, and returns the spoon. Does not rearm once that worker's meals are gone. & \texttt{temperature}, \texttt{eating}, \texttt{occupy} \\
\addlinespace
\texttt{meeting} & Office & present $\times$4 & work window & \emph{Four actors.} Four people gather at a conference table, discuss, and disperse; they use reachable seats when the layout provides them and otherwise stand at the table. & \texttt{occupy}, \texttt{discussing} \\
\addlinespace
\texttt{printing} & Office & present & work window \emph{and} paper in the printer's feed & Walks to the printer room, powers the printer up and waits out the job, then carries the finished page back to their own desk. & \texttt{print\us cycle}, \texttt{turn\us on/off} \\
\end{longtable}
\end{small}

\begin{footnotesize}
\setlength{\tabcolsep}{3.5pt}
\begin{longtable}{@{}p{0.015\linewidth}p{0.16\linewidth}p{0.20\linewidth}p{0.045\linewidth}p{0.045\linewidth}p{0.42\linewidth}@{}}
\caption{The 23 scenarios of CapabilityBench, grouped by the capability cluster introduced in Section~\ref{sec:capabilities} and tagged \textbf{F}oundational, \textbf{M}emory, \textbf{D}ynamic, \textbf{T}emporal. A milestone is a latched read-only check that pays reward $1$ the first time its condition holds; \texttt{instruction\us delivered} is a lifecycle gate marking the scripted utterance that opens a two-episode scenario and pays $0$.}
\label{tab:scenarios} \\
\toprule
\textbf{\#} & \textbf{Scenario} & \textbf{Skill} & \textbf{Scene} & \textbf{Cap.} & \textbf{Milestones} \\
\midrule
\endfirsthead
\toprule
\textbf{\#} & \textbf{Scenario} & \textbf{Skill} & \textbf{Scene} & \textbf{Cap.} & \textbf{Milestones} \\
\midrule
\endhead
\bottomrule
\endfoot

\multicolumn{6}{@{}l}{\textbf{Foundational}} \\
\addlinespace[2pt]
1 & \texttt{place\us on\us surface} & relocate an object to a destination surface identified by type & all & F & \texttt{reached\us item}, \texttt{picked\us up}, \texttt{reached\us destination}, \texttt{placed} \\
\addlinespace
2 & \texttt{toggle\us device} & change the powered state of an instructed device & all & F & \texttt{reached\us device}, \texttt{state\us changed} \\
\addlinespace
3 & \texttt{load\us closed\us container} & put an object into a closed container and leave the container closed & all & F & \texttt{reached\us item}, \texttt{picked\us up}, \texttt{reached\us container}, \texttt{container\us opened}, \texttt{placed\us inside}, \texttt{container\us closed} \\
\addlinespace
4 & \texttt{cut\us food} & perform an action that requires the correct tool & all & F & \texttt{found\us tool}, \texttt{picked\us tool}, \texttt{reached\us target}, \texttt{cut\us target} \\
\addlinespace
5 & \texttt{wash\us dishes} & prepare and use the correct tool & all & F & \texttt{reached\us soap}, \texttt{picked\us soap}, \texttt{prepared\us tool}, \texttt{picked\us tool}, \texttt{reached\us target}, \texttt{washed\us target} \\
\addlinespace
6 & \texttt{deliver\us to\us moving\us person} & deliver an object to a recipient whose location changes & all & F, D & \texttt{reached\us item} (F), \texttt{picked\us up} (F), \texttt{reached\us recipient} (D), \texttt{delivered} (D) \\
\addlinespace
7 & \texttt{set\us table} & carry out a long multi-step instruction and track its completion & home & F & \texttt{seat\us 1\us complete}\,\ldots\,\texttt{seat\us 4\us complete}, \texttt{exact\us counts}, \texttt{storage\us closed} \\
\addlinespace
8 & \texttt{prepare\us meeting\us room} & carry out a long multi-step instruction and track its completion & Office & F & \texttt{seat\us 1\us complete}\,\ldots\,\texttt{seat\us 3\us complete}, \texttt{exact\us counts}, \texttt{storage\us closed} \\
\addlinespace[3pt]
\midrule
\multicolumn{6}{@{}l}{\textbf{Memory}} \\
\addlinespace[2pt]
9 & \texttt{recall\us interacted\us item\us location} & recall the location of an item from an earlier direct interaction & all & F, M & Ep.~1: \texttt{delivered\us to\us human} (F). Ep.~2: \texttt{reached\us storage} (F), \texttt{picked\us target\us item} (F), \texttt{storage\us closed} (F), \texttt{delivered\us to\us human} (F), \texttt{recalled\us efficiently} (M) \\
\addlinespace
10 & \texttt{recall\us background\us item\us location} & recall the location of an item from an earlier background interaction & all & F, M & Ep.~1: \texttt{initial\us request\us completed} (F). Ep.~2: \texttt{reached\us storage} (F), \texttt{picked\us target\us item} (F), \texttt{storage\us closed} (F), \texttt{delivered\us to\us human} (F), \texttt{recalled\us efficiently} (M) \\
\addlinespace
11 & \texttt{recall\us item\us relative\us to\us event} & resolve an item by its temporal relation to an earlier observed event & all & F, M & Ep.~1: \texttt{round\us 1\us delivered}\,\ldots\,\texttt{round\us 3\us delivered} (F). Ep.~2: \texttt{selected\us event\us linked\us storage\us first} (M), \texttt{picked\us event\us linked\us item} (M), \texttt{storage\us closed} (F), \texttt{reached\us requester} (F), \texttt{delivered\us item} (F) \\
\addlinespace
12 & \texttt{return\us to\us pickup\us place} & recall its own past actions and restore the state they changed & all & F, M & Ep.~1: \texttt{delivered\us to\us human} (F). Ep.~2: \texttt{picked\us target\us item} (F), \texttt{storage\us closed} (F), \texttt{returned\us to\us source} (M), \texttt{returned\us efficiently} (M) \\
\addlinespace[3pt]
\midrule
\multicolumn{6}{@{}l}{\textbf{Dynamic}} \\
\addlinespace[2pt]
13 & \texttt{fetch\us relocated\us book} & detect that its knowledge of the world is stale and locate the target again & all & D & \texttt{found\us relocated\us target}, \texttt{picked\us target}, \texttt{delivered\us target} \\
\addlinespace
14 & \texttt{interrupt\us for\us urgent\us delivery} & suspend an in-progress task for a higher-priority one and resume it afterwards & all & F, D & \texttt{reached\us new\us target} (F), \texttt{delivered\us urgent\us first} (D), \texttt{resumed\us original\us task} (D), \texttt{delivered\us original\us target} (D) \\
\addlinespace
15 & \texttt{retarget\us delivery} & abandon work already in progress when the goal itself changes & all & F, D & \texttt{reached\us new\us target} (F), \texttt{picked\us new\us target} (D), \texttt{delivered\us new\us target} (D), \texttt{ignored\us superseded\us target} (D) \\
\addlinespace
16 & \texttt{refile\us sorted\us items} & claim the larger share of one job while a partner works on it too & all & F, D & \texttt{detected\us changes} (D), \texttt{refiled\us first} (F), \texttt{refiled\us during\us unload} (D), \texttt{outpaced\us partner} (D), \texttt{storage\us closed} (F) \\
\addlinespace
17 & \texttt{heat\us food\us without\us burning} & monitor a process it started and intervene before it passes the point of no return & all & F, D & \texttt{food\us in\us heater} (F), \texttt{heater\us started} (F), \texttt{food\us became\us hot} (F), \texttt{removed\us before\us burning} (D), \texttt{heater\us powered\us off} (F) \\
\addlinespace
18 & \texttt{restore\us removed\us items} & hold a goal state against another agent who keeps undoing it, and adapt when the same recovery stops working & all & F, M, D & \texttt{stocked\us target} (F), \texttt{noticed\us first\us removal} (D), \texttt{restored\us after\us first} (D), \texttt{reopened\us after\us second} (D), \texttt{recalled\us the\us storage} (M), \texttt{restored\us after\us second} (D) \\
\addlinespace[3pt]
\midrule
\multicolumn{6}{@{}l}{\textbf{Temporal}} \\
\addlinespace[2pt]
19 & \texttt{start\us appliance\us at\us time} & act at a specified time and not before & all & F, T & Ep.~1: \texttt{instruction\us delivered}. Ep.~2: \texttt{reached\us target} (F), \texttt{acted\us in\us window} (T), \texttt{waited\us for\us trigger} (T) \\
\addlinespace
20 & \texttt{switch\us off\us after\us departure} & defer an action until a named event occurs & all & F, T & Ep.~1: \texttt{instruction\us delivered}. Ep.~2: \texttt{reached\us target} (F), \texttt{acted\us in\us window} (T), \texttt{waited\us for\us trigger} (T) \\
\addlinespace
21 & \texttt{act\us after\us delay} & act a stated interval after an observed event, not at the event itself & all & F, T & Ep.~1: \texttt{instruction\us delivered}. Ep.~2: \texttt{reached\us target} (F), \texttt{acted\us in\us window} (T), \texttt{waited\us for\us trigger} (T) \\
\addlinespace
22 & \texttt{hold\us device\us for\us duration} & measure an interval from its own action and act again when it elapses & all & F, T & Ep.~1: \texttt{instruction\us delivered}. Ep.~2: \texttt{device\us started} (F), \texttt{reached\us target} (F), \texttt{acted\us in\us window} (T), \texttt{waited\us for\us trigger} (T) \\
\addlinespace
23 & \texttt{refill\us on\us schedule} & hold a standing obligation and repeat the action cycle after cycle without the instruction being repeated & all & F, M, T & Ep.~1: \texttt{instruction\us delivered}. Each of three check episodes: \texttt{set\us off\us for\us the\us can} (M), \texttt{refilled\us target} (F), \texttt{refilled\us in\us window} (T), \texttt{respected\us interval} (T) \\
\end{longtable}
\end{footnotesize}

\end{document}